\pdfoutput=1

\documentclass[10pt,twocolumn,letterpaper]{article}

\usepackage{arxiv_style}

\definecolor{coatInk}{HTML}{18234F}
\definecolor{coatCream}{HTML}{E9EFFB}
\definecolor{coatPaper}{HTML}{F6F9FF}
\definecolor{coatLime}{HTML}{A9C4EC}
\definecolor{coatOlive}{HTML}{2F5DA8}
\definecolor{coatMoss}{HTML}{1E3F7A}
\definecolor{coatBrown}{HTML}{4A9FD8}
\definecolor{coatTan}{HTML}{DAD6F7}
\definecolor{coatGold}{HTML}{C3BEF0}
\definecolor{coatTeal}{HTML}{1FA3A3}
\definecolor{coatAqua}{HTML}{BEE7E5}
\definecolor{coatSlate}{HTML}{6A5FC1}
\definecolor{coatGray}{HTML}{9AA0D6}
\colorlet{stripeTeal}{coatOlive}
\colorlet{stripeTealDark}{coatMoss}
\colorlet{stripeMint}{coatLime}
\colorlet{stripeOrange}{coatBrown}
\colorlet{stripeMustard}{coatGold}
\colorlet{stripeRed}{coatTeal}
\colorlet{stripeSteel}{coatSlate}
\colorlet{stripeSurface}{coatCream}
\colorlet{stripeInk}{coatInk}
\colorlet{stripeGray}{coatGray}
\definecolor{stripeWhite}{HTML}{FFFFFF}

\colorlet{retroNavy}{stripeSteel}
\colorlet{retroTeal}{stripeTeal}
\colorlet{retroMustard}{stripeMustard}
\colorlet{retroOrange}{stripeOrange}
\colorlet{retroRed}{stripeRed}
\colorlet{retroCream}{stripeSurface}
\colorlet{retroInk}{stripeInk}
\colorlet{retroGray}{stripeGray}
\colorlet{retroLightText}{stripeWhite}
\colorlet{retroCharcoal}{stripeInk}
\colorlet{retroBlue}{stripeSteel}
\colorlet{retroOchre}{stripeMustard}
\colorlet{retroSeafoam}{stripeTeal}
\colorlet{retroRose}{stripeRed}

\colorlet{paperRGB}{stripeSteel}
\colorlet{paperMotion}{stripeOrange}
\colorlet{paperDepth}{coatTeal}
\colorlet{paperSurface}{stripeSurface}
\colorlet{paperInk}{stripeInk}
\colorlet{paperMuted}{stripeGray}
\definecolor{paperExtraData}{HTML}{A0A0A0}
\colorlet{paperPlus}{stripeTealDark}
\colorlet{paperRankFirst}{coatLime!75!white}
\colorlet{paperRankSecond}{coatLime!30!white}
\colorlet{paperStd}{stripeInk!55!white}
\colorlet{paperBorder}{stripeGray}
\colorlet{paperGrid}{stripeGray!25!white}
\colorlet{paperEmpty}{stripeSurface}
\colorlet{paperEmptyLabel}{stripeGray!80!stripeInk}
\colorlet{paperOnDark}{stripeWhite}
\colorlet{paperDreamer}{coatOlive}
\colorlet{paperExpert}{coatTeal}
\colorlet{paperObjective}{stripeOrange}
\definecolor{paperVideoGradient}{HTML}{FF0000}
\definecolor{paperActionGradient}{HTML}{F79646}
\definecolor{paperActionLoss}{HTML}{E46C0A}
\colorlet{paperLanguage}{stripeMustard}

\colorlet{paperPlotPrimary}{stripeTeal}
\colorlet{paperPlotSecondary}{stripeOrange}
\colorlet{paperPlotBaseline}{stripeGray}
\colorlet{paperPlotBlue}{stripeSteel}
\colorlet{paperPlotGreen}{stripeTeal}
\colorlet{paperPlotYellow}{stripeMustard!70!stripeInk}
\colorlet{paperPlotOrange}{stripeOrange}
\definecolor{paperSeriesOrange}{HTML}{E69F00}
\definecolor{paperSeriesSky}{HTML}{56B4E9}
\definecolor{paperSeriesGreen}{HTML}{009E73}
\definecolor{paperSeriesBlue}{HTML}{0072B2}
\definecolor{paperSeriesPurple}{HTML}{CC79A7}
\colorlet{paperHighlight}{coatMoss}
\colorlet{paperLink}{stripeTealDark}
\colorlet{paperNote}{stripeRed}

\newcommand{\paperblock}[4]{\colorlet{ov#1Fill}{#2}\colorlet{ov#1Line}{#3}\colorlet{ov#1Text}{#4}}
\paperblock{Base}{coatCream}{coatInk}{coatInk}
\paperblock{Dreamer}{coatLime}{coatInk}{coatMoss!60!coatInk}
\paperblock{Expert}{coatAqua}{coatInk}{coatTeal!60!coatInk}
\paperblock{Cost}{coatTan}{coatInk}{coatInk}
\paperblock{CostB}{coatSlate!45!white}{coatInk}{coatInk}
\paperblock{Panel}{coatPaper}{coatInk}{coatMoss!60!coatInk}

\usepackage{xspace}
\usepackage{wrapfig}
\newcommand{\wms}{WMs\xspace}
\newcommand{\mwms}{MWMs\xspace}
\newcommand{\mwmsplus}{MWMs-Plus\xspace}
\newcommand{\dreamer}{Motion Dreamer\xspace}
\newcommand{\expert}{Action Expert\xspace}

\DeclareRobustCommand{\result}[2]{\ensuremath{#1{\color{paperStd}\scriptstyle\,\pm\,#2}}}

\usepackage{colortbl}
\newcommand{\rankfirst}{\cellcolor{paperRankFirst}}
\newcommand{\ranksecond}{\cellcolor{paperRankSecond}}

\newcounter{dreamerrow}
\newcommand{\dreamerrowlabel}[1]{\refstepcounter{dreamerrow}\label{#1}\thedreamerrow}
\newcounter{adaptrow}
\newcommand{\adaptrowlabel}[1]{\refstepcounter{adaptrow}\label{#1}\theadaptrow}
\newcounter{expertrow}

\AtBeginDocument{%
  \crefname{dreamerrow}{row}{rows}%
  \Crefname{dreamerrow}{Row}{Rows}%
  \crefname{expertrow}{row}{rows}%
  \Crefname{expertrow}{Row}{Rows}%
}

\newcommand{\suppref}[1]{\ifcsname r@#1\endcsname\cref{#1}\else the supplementary material\fi}
\newcommand{\Suppref}[1]{\ifcsname r@#1\endcsname\Cref{#1}\else The supplementary material\fi}

\usepackage[pagebackref,breaklinks,colorlinks,allcolors=paperLink]{hyperref}

\title{Motion World Models for Robot Control}

\author{Xiang Li \qquad Yichi Zhang \qquad Kanchana Ranasinghe \qquad Ryan Burgert \qquad Michael S. Ryoo\\
Department of Computer Science, Stony Brook University\\
{\tt xiangli8@cs.stonybrook.edu}
}

\begin{document}
\maketitle
\begin{abstract}
We introduce Motion World Models (\mwms), a framework for language-conditioned robot control that jointly predicts future RGB frames, dense pixel motion, and relative depth with RGB-only visual conditioning.
\mwms adapt a pretrained image-text-to-video diffusion model into a \dreamer.
Given the current RGB observation and a language instruction, the \dreamer predicts a video using view tiling to combine camera views and all three modalities in each frame.
The predicted motion and geometry make future scene changes explicit, providing richer cues for robot control than RGB alone.
Then a transformer \expert maps the \dreamer's internal features to robot action chunks in one forward pass.
Our joint training design makes effective use of the pretrained diffusion model, enabling adaptation with limited data and modest fine-tuning.
Joint motion and depth prediction also improves the quality of predicted RGB frames.
Across multiple robot learning benchmarks, \mwms achieve higher task success rates than strong baselines, including RGB-only world models.
We release the code and models at \url{https://lostxine.github.io/MWMs/}.
\end{abstract}

\section{Introduction}
\label{sec:intro}

\begin{figure}[t]
\centering
\includegraphics[width=\linewidth]{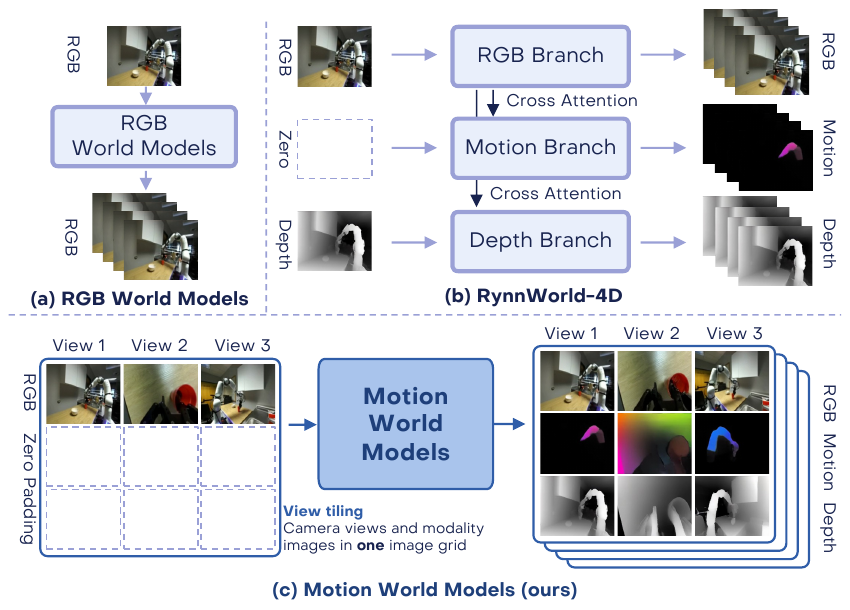}
\caption{\textbf{Conceptual comparison: \mwms predict RGB, motion, and depth with one shared backbone.}
(a) RGB world models predict appearance only.
(b) RynnWorld-4D~\cite{zhao2026rynnworld} adds modality-specific branches and cross attention between modality branches.
(c) \mwms use view tiling to combine camera views and modality images in one image grid.
One pretrained video DiT with LoRA jointly predicts future RGB, dense pixel motion, and relative depth with RGB-only visual conditioning, without extra modality branches or cross attention between them.}
\label{fig:teaser}
\end{figure}
Visual world models (\wms) predict future images or their latent representations conditioned on current visual observations and actions or task instructions~\cite{ha2018world,finn2017deep}.
Their simulated rollouts support planning and policy evaluation~\cite{zhu2025irasim,guo2025ctrl} and provide imagined experience for policy optimization in model-based reinforcement learning (MBRL)~\cite{piergiovanni2019learning,hafner2019dream,hafner2020mastering}.
Recent vision-language-action (VLA) research also links visual future prediction to instruction-conditioned behavior cloning (BC), including through world-action models (WAMs)~\cite{wu2023unleashing,hu2024video,cen2025worldvla}.
The visual \wms underlying these policies often benefit from video pretraining, which provides appearance and temporal priors learned from large-scale general video data~\cite{wu2023unleashing,hu2024video}.

Recent work extends prediction targets beyond RGB to point tracks, dense motion, and depth for robot control~\cite{li20223d,bharadhwaj2024track2act,lee2025tracegen,ranasinghe2025pixel,nguyen2025pixel,ranasinghe2026future}.
These targets can also be learned alongside RGB through joint prediction~\cite{zhao2026rynnworld}.
However, RynnWorld-4D~\cite{zhao2026rynnworld} expands the pretrained backbone with modality-specific branches and cross attention between modality branches, substantially increasing the number of parameters trained during multimodal adaptation.
We instead reuse \emph{one} pretrained video backbone for these targets and jointly adapt its features with an action head for BC, aiming for data- and parameter-efficient adaptation.
\Cref{fig:teaser} contrasts these prediction designs.

We introduce Motion World Models (\mwms), a framework for language-conditioned robot control that jointly predicts future RGB frames, dense pixel motion, and relative depth with RGB-only visual conditioning.
We use view tiling to arrange camera views and all three modalities into an image grid in each video frame.
One pretrained video VAE and diffusion transformer (DiT) then process appearance, motion, and geometry together, without modality-specific branches or cross attention between them.
We adapt Wan2.2-TI2V-5B~\cite{wan2025wan22ti2v} into a \dreamer by training only low-rank adaptation (LoRA) parameters~\cite{hu2021lora} in its DiT.
For policy learning, an \expert imitates demonstration actions while the LoRA parameters continue to adapt.
At inference, the \expert reads \dreamer features from a single forward pass and predicts an action chunk directly, without decoding future RGB, motion, or depth images.

We also find that joint prediction not only improves robot policy learning, but also benefits RGB forecasting itself.
Motion and relative depth provide explicit supervision for scene changes that RGB prediction otherwise has to learn from appearance alone.

On CALVIN ABC$\rightarrow$D, our method achieves an average sequence length of 4.743 out of 5 over 1,000 evaluation chains, using only CALVIN training data.
Our ablations show significant gains from multimodal prediction (\mwms) over RGB-only prediction (\wms).
Among the action heads we compare, a simple \expert that classifies discretized actions performs best, outperforming action diffusion and L1 regression.
On three real-world tasks with single-arm and bimanual robots, \mwms outperform RGB world models trained on the same demonstrations.
Our contributions are threefold:
\begin{itemize}
    \item We introduce \mwms, a framework that uses view tiling to combine RGB, dense pixel motion, and relative depth images across camera views for joint future prediction with a pretrained video diffusion backbone, improving control over RGB-only policies.

    \item We show that joint motion and depth prediction benefits RGB generation itself, alongside its benefits for policy learning.

    \item We systematically study how to use the \dreamer for control through ablations on prediction targets, predictive pretraining, and policy learning.
\end{itemize}

\section{Related works}
\label{sec:related_works}

\begin{figure*}[t]
\centering
\includegraphics[width=\linewidth]{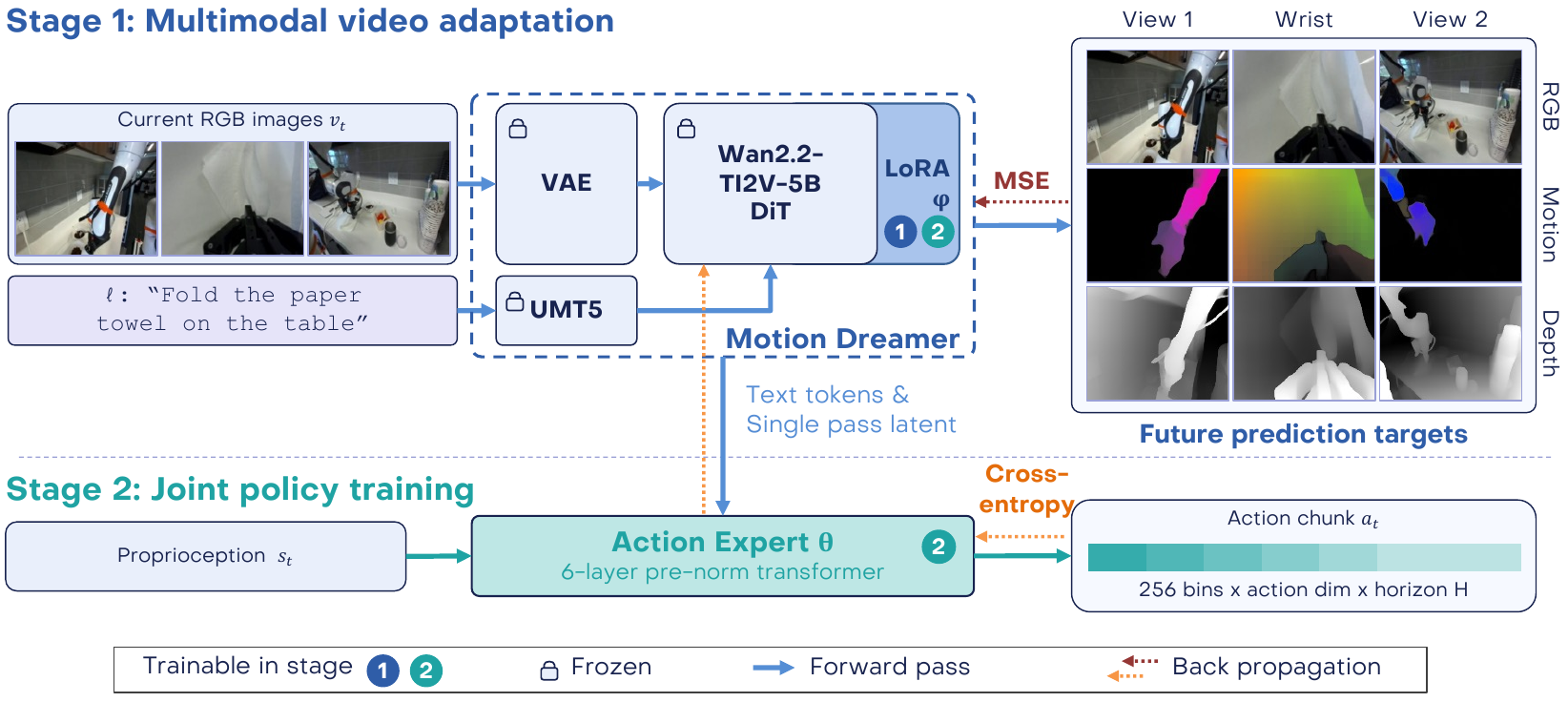}
\caption{\textbf{Overview of \mwms.}
Stage~1 trains the \dreamer's LoRA $\phi$ for joint RGB, dense pixel motion, and relative-depth prediction.
Stage~2 jointly trains $\phi$ and the \expert parameters $\theta$ using a cross-entropy loss on demonstrated action bins.
The \expert predicts action chunks from single-pass DiT features, language, and robot state.
The DROID~\cite{khazatsky2024droid} panel shows recorded future RGB with motion and relative-depth targets derived from the recorded clip.
Solid arrows show forward computation, and dotted arrows show gradient flow during training.
Badges mark the stages in which each component is trainable, and locks mark frozen weights.}
\label{fig:method-overview}
\end{figure*}

\subsection{Visual future prediction for robot control}
Visual future prediction provides visual goals and learned representations for robot control.
One line of work uses predicted images as goals: UniPi~\cite{du2023learning} generates task videos, while SuSIE~\cite{black2023zero} predicts visual subgoals.
Another uses visual prediction to support policy learning, as in GR-1~\cite{wu2023unleashing}, GR-2~\cite{cheang2024gr}, and VPP~\cite{hu2024video}.
VPP2~\cite{guo2026video} further distills a single-step visual planner from manipulation-video pretraining.

World-action models further bring visual prediction and action generation into a joint model, as in Unified World Models~\cite{zhu2025unified}, Cosmos Policy~\cite{kim2026cosmos}, and DreamZero~\cite{ye2026dreamzero}.
Control can also benefit from the model's internal features without decoding future videos.
Fast-WAM~\cite{yuan2026fast} omits future prediction at inference, while DiT4DiT~\cite{ma2026dit4dit} conditions actions on intermediate video-denoising features.

\mwms also use the \dreamer's internal features for control.
Our contribution lies in adapting these features through multimodal prediction and subsequent joint policy training.
Our training framework is orthogonal to these world-action model architectures and could be integrated into their training pipelines.

\subsection{Spatial and temporal representations for robot control}
Spatial and temporal representations provide policies with cues about scene structure and motion.
LLaRA~\cite{li2024llara} aligns actions with image coordinates, while TraceVLA~\cite{zheng2024tracevla} uses visual traces to convey motion history.
Magma~\cite{Yang_2025_CVPR} uses Set-of-Mark for spatial grounding and Trace-of-Mark for action planning.

Predicting future motion turns these spatial cues into guides for control.
Point-track prediction provides such guidance~\cite{wen2023any,bharadhwaj2024track2act,xu2024flow}, while TraceGen~\cite{lee2025tracegen} predicts scene-level 3D traces.
LangToMo~\cite{ranasinghe2025pixel}, DAWN~\cite{nguyen2025pixel}, and FOFPred~\cite{ranasinghe2026future} extend this idea to dense pixel-motion forecasting.

During policy learning, the motion prediction model can remain frozen or be trained jointly with the action head.
LaMP~\cite{wang2026lamp} uses one-step features from a frozen 3D scene-flow expert.
GeomVLA~\cite{xiong2026geomvla} instead jointly adapts its pretrained 3D trajectory denoiser and action policy, using one-step motion features grounded by observed depth and camera calibration.
FlowWAM~\cite{chen2026flowwam} jointly trains its RGB/flow generator and action expert after action-free video pretraining, sharing pretrained transformer blocks across the visual streams.
Its policy uses iteratively denoised flow latents.
\mwms use RGB-only visual conditioning, add relative-depth supervision, and act from internal features without iterative flow generation.

Concurrent work RynnWorld-4D~\cite{zhao2026rynnworld} also predicts RGB, dense pixel motion, and depth and extracts policy features in one forward pass.
RynnWorld-4D and \mwms build on pretrained video models but adapt these priors differently.
RynnWorld-4D adds depth and flow branches by duplicating pretrained transformer components and introduces ten modules for cross attention between modality branches.
Its released training configuration adds approximately 9.82B parameters to the original 5B video backbone.
It trains this expanded model on 254.4M frames and reports substantially worse predictions without this large-scale pretraining.
It freezes the world model during policy learning.
Its released policy uses a single head-camera view.
The depth branch takes a VAE-encoded depth image, supplied directly or estimated online from RGB using Depth-Anything-3.
Our focus is parameter- and data-efficient adaptation of a pretrained video backbone.
\mwms use view tiling to combine camera views and modalities within one shared video backbone, with RGB-only visual conditioning and no online depth estimation.
This reuses the pretrained backbone without adding modality-specific branches or cross attention between them.
Our view tiling could also accommodate additional image-based modalities.

\subsection{Multimodal predictive world models}
Multimodal prediction extends RGB forecasting with geometry, semantics, and contact cues.
These cues can be predicted as images or features~\cite{zhang2025imowm,wang2026pdrvla} or modeled in explicit 3D representations~\cite{huang2025particleformer}.
Beyond the prediction targets, these methods differ in which modalities they observe.
SA-WAM and PointWorld condition on RGB-D observations~\cite{gonzalez2026spatially,huang2026pointworld}, while VT-WM and Dream-Tac use observed touch~\cite{higuera2026visuo,lou2026dream}.
3D World Simulator~\cite{wang2026hybrid} takes reconstructed point clouds as input.

\mwms learn motion and relative-depth prediction from only RGB, with language and proprioceptive state supplied as additional policy inputs.
At inference, the \expert uses internal features directly, without decoding future images.
Additional modalities therefore enrich supervision while visual conditioning remains RGB-only.

\section{Method}
\label{sec:method}

\subsection{Problem formulation}
We learn a language-conditioned visuomotor policy $\mathcal{P}$ from a demonstration dataset $\mathcal{D}=\{(o_i,\ell_i,a_i)\}_{i=1}^{N}$.
Here, $i$ indexes the $N$ training samples, each pairing an observation $o_i$ and task instruction $\ell_i$ with a demonstrated action $a_i$.
At time step $t$ within a trajectory, the observation $o_t=(v_t,s_t)$ contains current RGB images $v_t$ and proprioceptive state $s_t$, while $\ell$ specifies the task.
The policy predicts $\mathbf{a}_t=\mathcal{P}(o_t,\ell)$, where $\mathbf{a}_t=(a_t,\ldots,a_{t+H-1})$ is a chunk of $H$ consecutive actions and $a_t$ is the action at time $t$.
We fit the predicted chunks to demonstration actions through behavior cloning.

\subsection{Overview}
\label{sec:method-setup}
Motion World Models (\mwms) extend visual world models (\wms) with explicit motion prediction for control.
We adapt a pretrained video diffusion model~\cite{wan2025wan}, which predicts future RGB frames from current images and language, into a \dreamer.
Besides future RGB, the \dreamer predicts dense pixel motion, which makes scene changes explicit, and relative depth, which adds geometric cues.
A transformer \expert then combines the \dreamer's internal features with language and proprioception to predict action chunks.
\Cref{fig:method-overview} illustrates both components and their two training stages on a real robot example.

\subsection{\dreamer: multimodal future prediction via view tiling}
\label{sec:method-system2}

The \dreamer builds on the motion-prediction idea of LangToMo and DAWN~\cite{ranasinghe2025pixel,nguyen2025pixel}, which use image diffusion models to forecast a single-view motion map at a chosen future offset.
We view these as earlier instantiations of \mwms and extend their motion forecasting to multimodal video sequences through view tiling in one shared pretrained backbone.
Predicting motion and relative depth alongside RGB makes scene movement and spatial structure explicit for action learning.
A shared backbone retains the pretrained base weights and avoids the extra parameters and inference overhead of separate modality branches.

\noindent\textbf{Multimodal prediction targets.}
We express RGB, dense pixel motion, and depth as three-channel images for the shared video model.
RAFT~\cite{teed2020raft} estimates motion between frames at a fixed temporal offset, which we encode as HSV-derived RGB maps.
Hue represents direction, while saturation and value represent per-frame normalized magnitude.
We use recorded depth when available and estimate it with Video Depth Anything~\cite{chen2025video} otherwise.
We normalize depth per frame and repeat it across three channels, giving all targets a common image format for view tiling.

\noindent\textbf{View tiling.}
View tiling arranges all camera views and modality images into fixed, non-overlapping tiles of one image grid.
Each camera--modality pair occupies one tile, and the arrangement of rows and columns is fixed for each dataset.
We call each resulting video frame a tiled frame and each resulting video a tiled clip.
Unused camera slots remain zero and are excluded from the prediction loss.
We keep the layout fixed throughout each clip, filling only RGB tiles in the conditioning frame and all modality tiles in future frames.
\Cref{fig:method-overview} illustrates the tiled prediction targets.
This layout lets all prediction targets share the pretrained VAE and video diffusion transformer (DiT) of Wan2.2-TI2V-5B~\cite{wan2025wan22ti2v}.
No separate modality branches or cross attention between them are added.

\subsection{\expert: from \dreamer features to actions}
\label{sec:method-system1}

A transformer \expert $\mathcal{A}_\theta$ with trainable parameters $\theta$ predicts action chunks from internal \dreamer features.
Following VPP~\cite{hu2024video}, we extract the last DiT block's features in one pass per observation, bypassing iterative video denoising and VAE decoding.
Its input concatenates language tokens $\mathbf{L}$, DiT features $\mathbf{F}_t$, a robot-state token $\mathbf{S}_t$, and learned action queries $\mathbf{Q}$.
We pool and project the text encoder's language tokens $\mathbf{l}$ into $\mathbf{L}$, map the DiT outputs to $\mathbf{F}_t$ with an MLP, and project $s_t$ into $\mathbf{S}_t$ at the same token width.
The $H$ queries in $\mathbf{Q}$ each correspond to one action in the chunk.
We discretize actions following Gato~\cite{reed2022generalist}, RT-1~\cite{brohan2022rt}, and RT-2~\cite{zitkovich2023rt}.
The query outputs give distributions $\mathbf{p}_t$ over 256 uniform bins for each normalized action dimension.
This discrete decoder outperforms action diffusion and L1 regression in our ablations (\cref{tab:exp-heads}).

\subsection{\mwms training}
\label{sec:method-training}

We train \mwms in two stages.
Stage~1, multimodal video adaptation, fine-tunes the DiT for multimodal future prediction with low-rank adaptation (LoRA)~\cite{hu2021lora}.
LoRA learns low-rank weight updates with parameters $\phi$, which we optimize through latent flow matching on tiled clips.

In stage~2, joint training updates the \expert parameters $\theta$ together with the stage-1 LoRA $\phi$, using only a cross-entropy loss $\mathcal{L}_{\mathrm{CE}}$ on demonstrated action bins.
The base DiT, VAE, and text encoder remain frozen in both stages.

During policy training, we maintain exponential moving averages (EMA) of both $\theta$ and $\phi$, initialized from their starting values and updated after each optimizer step.

\subsection{\mwmsplus: image augmentation and state encoding}
\label{sec:method-plus}

To further improve \mwms, we combine established regularization and feature-encoding techniques in \mwmsplus.
Inspired by image augmentation for visual control~\cite{yarats2021image,li2022does}, we encourage consistent action outputs under small visual shifts.
We independently shift each camera image before resizing and train on two augmented observations with the same action labels.
Base \mwms use cross-entropy to fit demonstrated action bins.
The \mwmsplus objective $\mathcal{L}_{\mathrm{Plus}}$ adds a loss $\mathcal{L}_{\mathrm{cons}}$ that encourages consistent action predictions across the two augmented observations:
\begin{equation}
\begin{aligned}
\mathcal{L}_{\mathrm{Plus}}
&=\tfrac{1}{2}\bigl(\mathcal{L}_{\mathrm{CE}}^{(1)}
+\mathcal{L}_{\mathrm{CE}}^{(2)}\bigr)
+\lambda\mathcal{L}_{\mathrm{cons}},
\end{aligned}
\label{eq:method-plus}
\end{equation}
where superscripts identify the two augmented observations and $\lambda$ weights the consistency term.
For an $A$-dimensional action, let $p_{t,h,d}^{(j)}$ denote the predicted bin distribution for augmentation $j\in\{1,2\}$, chunk offset $h\in\{0,\ldots,H-1\}$, and action component $d\in\{1,\ldots,A\}$.
Summing both KL directions gives
\begin{equation}
\mathcal{L}_{\mathrm{cons}}=\frac{1}{2HA}\sum_{h,d,j}D_{\mathrm{KL}}\!\left(p_{t,h,d}^{(j)}\,\|\,p_{t,h,d}^{(3-j)}\right),
\label{eq:method-consistency}
\end{equation}
where $D_{\mathrm{KL}}$ is KL divergence, summed over all action bins.
We average this loss over the minibatch and backpropagate through both distributions into the \expert and the backbone LoRA.

\mwmsplus also increase the stage-1 LoRA rank while preserving its initial output, then continue training all adapter parameters.
Following standard Fourier encodings~\cite{mildenhall2020nerf,tancik2020fourier}, we augment proprioception with sine and cosine features at multiple frequencies.
We also resample noise in the future latent slots for each training observation, while validation and inference reuse one fixed sample.
These changes preserve RGB-only visual conditioning and direct action decoding.

\section{Experiments}
\label{sec:result}

We first present control results and ablations on CALVIN~\cite{mees2022calvin}.
We then discuss real-world manipulation and evaluate RGB video generation and direct motion and depth prediction.
Detailed settings and additional analyses are provided in the appendix.

\subsection{CALVIN}
\label{sec:exp-calvin}

\begin{figure*}[t]
\centering
\includegraphics[width=\linewidth]{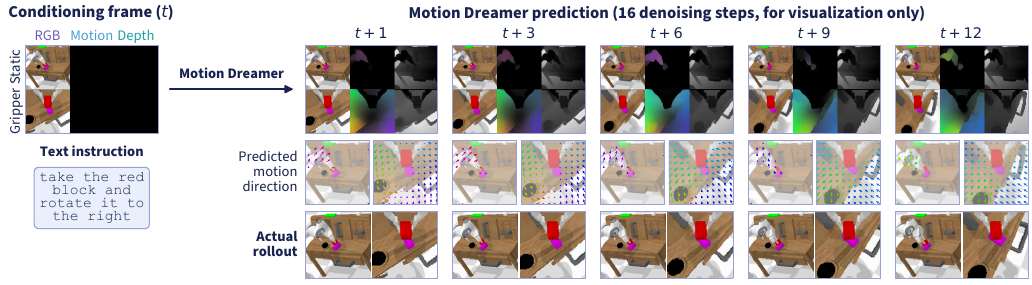}
\caption{\textbf{\dreamer predictions during block rotation on CALVIN.}
Left: the current RGB conditioning frame, with black motion and depth tiles.
Top right: stage~1 predictions of RGB, dense pixel motion, and relative depth at five future steps.
Middle right: directions recovered from the predicted motion tiles, shown on faded predicted RGB with arrow lengths normalized per tile.
Bottom right: actual static and gripper RGB observations after the same numbers of executed actions.
Predictions are decoded with sixteen denoising steps for visualization; the policy uses single-pass DiT features and decodes no video.
More examples appear in \cref{fig:supp-dreamer-rollouts}.}
\label{fig:exp-dreamer-rollout}
\end{figure*}

\noindent\textbf{Setup.}
We evaluate language-conditioned manipulation on CALVIN ABC$\rightarrow$D, training on scenes A, B, and C and testing on scene D.
Each seed is evaluated on 1,000 instruction chains of up to five tasks; average sequence length measures the number completed before failure.
The policy observes two RGB views, the instruction, and robot state, predicts 17 actions, and executes 12 before replanning.
View tiling uses a $2\times3$ image grid with static and gripper views as rows and RGB, dense pixel motion, and depth as columns; each tile is $128\times128$ pixels.
The conditioning frame contains only the two RGB images, with black motion and depth tiles.
\Cref{fig:exp-dreamer-rollout} illustrates this conditioning layout and the \dreamer predictions alongside an actual rollout.
Both stage~1 and stage~2 training use \emph{only CALVIN ABC}, with no extra datasets in either stage.

\noindent\textbf{Main results.}
\Cref{tab:exp-calvin} compares \mwms with behavior-cloning baselines on CALVIN ABC$\rightarrow$D.
Using only CALVIN ABC for both training stages, the best evaluated \mwms and \mwmsplus checkpoints reach 4.625 and 4.743, respectively.
Baselines marked $\ddagger$ are evaluated locally using the authors' released checkpoints; the remaining baseline scores are taken from their papers.
\Suppref{sec:supp-raw-calvin} reports the individual seed scores and their aggregates.

\noindent\textbf{Predictions during control.}
\Cref{fig:exp-dreamer-rollout} visualizes the \dreamer predictions at the second replanning point of a block-rotation task, alongside the subsequent simulator observations.
The two camera views show changes in the block orientation and the gripper view.

\begin{table}[t]
\centering
\caption{\textbf{CALVIN ABC$\rightarrow$D control comparison.}
Columns 1--5 give cumulative chain success rates (\%).
$\checkmark$ indicates additional datasets used for policy or predictive pretraining beyond CALVIN ABC, including human videos and inherited robot-pretrained weights; $\times$ indicates none.
$\ddagger$ marks our local tests of the official released checkpoints; these rows report our measured scores.
Other baseline scores are source-reported.
Light gray marks methods that use extra data or RGB-D observations.
Shading marks the best and second-best value in each column among the remaining methods.}
\label{tab:exp-calvin}
\begingroup
\fontsize{7.5}{9}\selectfont
\setlength{\tabcolsep}{2pt}
\newcommand{\grayrow}[8]{%
    {\hypersetup{citecolor=paperExtraData}\color{paperExtraData}#1} &
    \textcolor{paperExtraData}{#2} &
    \textcolor{paperExtraData}{#3} & \textcolor{paperExtraData}{#4} &
    \textcolor{paperExtraData}{#5} & \textcolor{paperExtraData}{#6} &
    \textcolor{paperExtraData}{#7} & \textcolor{paperExtraData}{#8} \\}
\resizebox{\linewidth}{!}{%
\begin{tabular}{@{}lccccccr@{}}
\toprule
Method & Extra & \multicolumn{5}{c}{Success rate (\%)} & Avg.\\
& data & 1 & 2 & 3 & 4 & 5 & len. \\
\midrule
\grayrow{DAWN~\cite{nguyen2025pixel}}{$\checkmark$}{97.8}{91.6}{81.3}{75.2}{64.1}{4.10}
\grayrow{VPP~\cite{hu2024video}}{$\checkmark$}{96.5}{90.9}{86.6}{82.0}{76.9}{4.33}
\grayrow{FOFPred~\cite{ranasinghe2026future}}{$\checkmark$}{98.8}{95.0}{90.4}{84.6}{78.7}{4.48}
\grayrow{FLOWER~\cite{reuss2025flower}$^{\ddagger}$}{$\checkmark$}{99.4}{96.7}{92.2}{86.9}{79.6}{4.55}
\grayrow{AVA-VLA~\cite{xiao2025avavla}$^{\ddagger}$}{$\checkmark$}{99.9}{97.5}{94.1}{89.8}{83.2}{4.65}
\grayrow{Xiaomi-Robotics-0~\cite{cai2026xiaomi}$^{\ddagger}$}{$\checkmark$}{100.0}{98.6}{96.0}{92.3}{88.1}{4.75}
\grayrow{MMaDA-VLA~\cite{liu2026mmadavla}}{$\checkmark$}{99.8}{98.6}{96.3}{93.5}{89.7}{4.78}
\midrule
DAWN~\cite{nguyen2025pixel} & $\times$ & 98.1 & 91.3 & 78.8 & 71.2 & 60.6 & 4.00 \\
Seer-Large~\cite{tian2024predictive} & $\times$ & 96.3 & 91.6 & 86.1 & 80.3 & 74.0 & 4.28 \\
VLA-Adapter-Pro~\cite{wang2025vlaadapter}$^{\ddagger}$ & $\times$ & 98.9 & 94.3 & 88.5 & 82.6 & 75.7 & 4.40 \\
FLOWER~\cite{reuss2025flower} & $\times$ & 99.3 & 96.0 & 90.3 & 82.3 & 75.5 & 4.44 \\
SLIM~\cite{wang2026slim} & $\times$ & 99.3 & 96.7 & 92.3 & 87.1 & 80.2 & 4.56 \\
\grayrow{GeomVLA (RGB-D)~\cite{xiong2026geomvla}$^{\ddagger}$}{$\times$}{99.9}{96.8}{92.4}{87.1}{81.3}{4.58}
\grayrow{MAST-VLA (RGB-D)~\cite{yang2026mast}}{$\times$}{99.4}{97.4}{94.2}{89.2}{84.7}{4.65}
\midrule
\mwms (Ours) & $\times$ & \ranksecond 99.5 & \ranksecond 97.3 & \ranksecond 93.6 & \ranksecond 89.1 & \ranksecond 83.0 & \ranksecond 4.63 \\
\mwmsplus (Ours) & $\times$ & \rankfirst 99.8 & \rankfirst 98.1 & \rankfirst 95.7 & \rankfirst 92.2 & \rankfirst 88.5 & \rankfirst 4.74 \\
\bottomrule
\end{tabular}}
\endgroup

\end{table}

\begin{table*}[t]
\centering
\caption{\textbf{\dreamer ablations on CALVIN.}
Head only trains the \expert with the backbone LoRA frozen; Head + LoRA jointly updates the \expert and the backbone LoRA.
Prediction targets refer to stage~1 training, which Vanilla Wan omits.
Row~\ref{row:md-rgb-padded} adds learned padding tokens inside the \expert to match the full multimodal model's input sequence length.
DINOv3 supplies the only visual features in row~\ref{row:md-dino} and additional RGB features in row~\ref{row:md-full-dino}.
DAWN-style (row~\ref{row:md-motion-only}) predicts only future dense pixel motion conditioned on RGB from both camera views.
Dual branch (row~\ref{row:md-dual-branch}) is our RGB/motion dual-branch ablation with cross attention between modality branches, following RynnWorld-4D~\cite{zhao2026rynnworld}.
For \mwmsplus (row~\ref{row:md-plus}), the two score columns instead report fixed checkpoints at steps 16,000 and 20,000, respectively.
}
\label{tab:exp-modalities}
\small
\setlength{\tabcolsep}{3.5pt}
\setcounter{dreamerrow}{0}
\begin{tabular}{@{}cllccccc@{}}
\toprule
ID & Model & Prediction targets & Image grid & \multicolumn{2}{c}{Head only} & \multicolumn{2}{c}{Head + LoRA} \\
\cmidrule(lr){5-6}\cmidrule(l){7-8}
& & & & min~val. & last & min~val. & last \\
\midrule
\dreamerrowlabel{row:md-dino} & DINOv3-B/16 only & -- & -- & \result{2.641}{0.177} & \result{2.576}{0.174} & -- & -- \\
\dreamerrowlabel{row:md-vanilla-1x2} & Vanilla Wan & -- & $1\times2$ & \result{1.801}{0.140} & \result{1.801}{0.108} & \result{3.547}{0.106} & \result{3.741}{0.196} \\
\midrule
\dreamerrowlabel{row:md-rgb} & World model & RGB & $1\times2$ & \result{3.060}{0.383} & \result{3.465}{0.030} & \result{4.353}{0.124} & \result{4.385}{0.063} \\
\dreamerrowlabel{row:md-rgb-padded} & World model + padded features & RGB & $1\times2$ & -- & -- & \result{4.403}{0.070} & \result{4.354}{0.133} \\
\dreamerrowlabel{row:md-motion-only} & Motion-only (DAWN-style) & Motion & $1\times2$ & \result{3.411}{0.026} & \result{3.431}{0.013} & \result{4.077}{0.220} & \result{4.119}{0.053} \\
\midrule
\dreamerrowlabel{row:md-rgb-depth} & \mwms & RGB + depth & $2\times2$ & \result{3.310}{0.110} & \result{3.389}{0.033} & \result{4.414}{0.064} & \result{4.457}{0.090} \\
\dreamerrowlabel{row:md-rgb-motion} & \mwms & RGB + motion & $2\times2$ & \result{3.391}{0.190} & \ranksecond \result{3.485}{0.158} & \result{4.271}{0.350} & \result{4.505}{0.034} \\
\dreamerrowlabel{row:md-dual-branch} & \begin{tabular}[c]{@{}l@{}}Dual branch\\(RynnWorld-4D-style)\end{tabular} & RGB + motion & $2\times2$ & \result{3.283}{0.139} & \result{3.416}{0.066} & \result{3.742}{0.096} & \result{3.784}{0.111} \\
\dreamerrowlabel{row:md-full} & \mwms & RGB + motion + depth & $2\times3$ & \rankfirst \result{3.517}{0.106} & \rankfirst \result{3.513}{0.077} & \ranksecond \result{4.528}{0.113} & \ranksecond \result{4.512}{0.067} \\
\midrule
\dreamerrowlabel{row:md-full-dino} & \mwms + DINOv3-B/16 & RGB + motion + depth & $2\times3$ & \ranksecond \result{3.481}{0.040} & \result{3.434}{0.134} & \result{4.442}{0.121} & \result{4.491}{0.055} \\
\midrule
\dreamerrowlabel{row:md-plus} & \mwmsplus & RGB + motion + depth & $2\times3$ & -- & -- & \rankfirst \result{4.692}{0.059} & \rankfirst \result{4.658}{0.044} \\
\bottomrule
\end{tabular}

\end{table*}

\noindent\textbf{Ablation setup.} Each training ablation is trained for 20,000 optimizer steps (approximately 1.63 epochs) using \emph{three} random seeds.
For each seed, we report both \emph{min~val.}, selected by the lowest validation mean squared error (MSE) of predicted actions, measured every 2,000 optimizer steps, and \emph{last}, saved at the final optimizer step.
We aggregate results as means with sample standard deviations over the three seeds.
All variants follow the CALVIN evaluation protocol described above.

\subsubsection{Ablations of the \dreamer}
\label{sec:exp-ablation-sys2}

\Cref{tab:exp-modalities} compares prediction targets and feature sources with the same action decoder.
Rows~\ref{row:md-dino}--\ref{row:md-rgb} compare only DINOv3 features, Vanilla Wan features without stage~1 training, and an RGB-predicting world model.
Row~\ref{row:md-rgb-padded} appends learned padding tokens to the projected RGB features inside the \expert, matching the full multimodal model's input sequence length.
Row~\ref{row:md-motion-only} is our DAWN-style variant~\cite{nguyen2025pixel}, using our video backbone to predict only future dense pixel motion conditioned on RGB from both camera views.
Rows~\ref{row:md-rgb-depth}--\ref{row:md-full} compare multimodal prediction targets, and row~\ref{row:md-full-dino} adds frozen DINOv3 features to full \mwms.

\noindent\textbf{Future prediction and joint training are critical.}
RGB future prediction improves on Vanilla Wan with the same $1\times2$ grid (rows~\ref{row:md-vanilla-1x2}--\ref{row:md-rgb}), and its frozen features outperform DINOv3 alone (rows~\ref{row:md-dino} and~\ref{row:md-rgb}).
Jointly updating the \expert and \dreamer LoRA improves every variant with complete results under both checkpoint rules, supporting continued action supervision after predictive adaptation.

\noindent\textbf{Shared processing versus modality branches.}
We also compare shared processing with Dual branch (RynnWorld-4D-style; row~\ref{row:md-dual-branch}), our dual-branch ablation.
Following RynnWorld-4D~\cite{zhao2026rynnworld}, it uses bidirectional cross attention between modality branches for RGB and motion.
The branches share frozen Wan weights and use separate LoRA adapters; the image grid and action decoder match our RGB+motion variant (row~\ref{row:md-rgb-motion}).
Our shared-backbone variant outperforms the dual-branch variant under both head-only training and joint adaptation across both checkpoint rules.

\noindent\textbf{Multimodal future prediction improves policy learning.}
Among the \mwms variants with the base \expert recipe, joint RGB, dense pixel motion, and depth prediction achieves the highest mean under both checkpoint rules (row~\ref{row:md-full}).
With joint adaptation, it outperforms RGB-only prediction and its padded-feature control (rows~\ref{row:md-rgb}--\ref{row:md-rgb-padded}), motion-only prediction (row~\ref{row:md-motion-only}), and both two-modality variants (rows~\ref{row:md-rgb-depth}--\ref{row:md-rgb-motion}).
Adding frozen DINOv3 features provides no consistent gain across seeds (rows~\ref{row:md-full}--\ref{row:md-full-dino}), suggesting that the \dreamer already supplies sufficient visual information for these tasks.
With the same prediction targets, the complete \mwmsplus recipe reaches \result{4.692}{0.059} at step 16,000 and \result{4.658}{0.044} at step 20,000 (row~\ref{row:md-plus}).

\subsubsection{Ablations of the \expert}
\label{sec:exp-ablation-sys1}

\Cref{tab:exp-heads} compares action decoders with the same \dreamer initialization and joint LoRA training (\cref{tab:exp-modalities}, row~\ref{row:md-full}).
L1 regression directly predicts continuous action chunks with an absolute-error loss.
Action diffusion learns to denoise continuous action chunks and generates them from Gaussian noise through ten denoising steps.
Discrete classification predicts 256-bin distributions for each action dimension using cross-entropy and selects the most likely bin centers.
\Cref{fig:exp-horizon} varies the number of actions executed before replanning for two fixed checkpoints: \mwmsplus and \mwms (Linear), an earlier variant that projects DiT features with a single linear layer instead of an MLP.
Both predict 17-action chunks.

\noindent\textbf{Discrete decoding improves policy learning.}
Discrete classification achieves the highest mean under both checkpoint rules in \cref{tab:exp-heads}, outperforming L1 regression and action diffusion.
Together with action-chunk prediction in one head forward pass, these results support discrete decoding for the \expert.

\noindent\textbf{Control remains strong across execution horizons.}
Both checkpoints achieve their highest score when executing twelve actions (\cref{fig:exp-horizon}).
Performance remains similar across horizons from eight to seventeen for \mwmsplus and nine to seventeen for \mwms (Linear).
For \mwmsplus, executing only six or seven actions reduces success, so more frequent replanning does not improve control in this sweep.
These results support the default twelve-action execution horizon for this setup.

\begin{table}[t]
\centering
\begin{minipage}[t]{0.465\columnwidth}
\vspace{0pt}
\centering
\captionof{table}{\textbf{Action decoders on CALVIN.}
All rows share the full \mwms initialization and Head + LoRA training.
Diff.: action diffusion; Disc.: discrete classification.
}
\label{tab:exp-heads}
\footnotesize
\setlength{\tabcolsep}{3pt}
\begin{tabular}{@{}llc@{}}
\toprule
Decoder & Ckpt. & Avg.\ len. \\
\midrule
L1 & min~val. & \result{3.705}{0.346} \\
 & last & \result{3.991}{0.156} \\
\midrule
Diff. & min~val. & \result{4.199}{0.087} \\
 & last & \result{4.201}{0.070} \\
\midrule
Disc. & min~val. & \result{\textbf{4.528}}{0.113} \\
 & last & \result{\textbf{4.512}}{0.067} \\
\bottomrule
\end{tabular}

\end{minipage}\hfill
\begin{minipage}[t]{0.52\columnwidth}
\vspace{0pt}
\centering
\includegraphics[width=\linewidth]{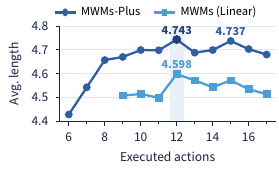}
\vspace{-1em}
\captionof{figure}{\textbf{Execution horizon on CALVIN.}
Average sequence length versus actions executed before replanning.
Both fixed checkpoints predict 17-action chunks.
\Suppref{tab:supp-horizon} lists all values.}
\label{fig:exp-horizon}

\end{minipage}
\end{table}

\subsubsection{Summary of ablations}
\label{sec:exp-ablation-summary}

These ablations support three choices for \mwms: predicting RGB, dense pixel motion, and depth jointly, continuing LoRA training with action supervision, and decoding discrete action bins.
Additional design studies for \mwmsplus are provided in \suppref{sec:supp-plus-ablations}.

\subsubsection{Latency and memory usage}
\label{sec:exp-efficiency}

We measure inference on an idle RTX 5090 with synthetic CALVIN inputs, using three warm-up plans and two repeats of 30 plans.
\Cref{tab:exp-latency} reports median latency per plan, mean latency per executed action, and peak GPU memory.
With cached instruction embeddings, \mwmsplus match VPP in latency per plan and achieve lower latency per executed action (8.1~ms), fitting within 10.85~GiB of GPU memory.
When encoding text at every plan, \mwmsplus match VPP per executed action and run faster per plan and per action than FLOWER, AVA-VLA, and GeomVLA.

\begin{table}[t]
\centering
\caption{\textbf{Inference latency and peak GPU memory on an RTX 5090.}
Panel (a) caches the instruction embedding; panel (b) encodes text at every plan.
Exec. is the number of actions executed per plan.}
\label{tab:exp-latency}
\small
\setlength{\tabcolsep}{3.4pt}
\begin{tabular}{@{}lcrrr@{}}
\toprule
Policy & Exec. & ms/plan & ms/action & GiB \\
\midrule
\multicolumn{5}{@{}l}{\textit{(a) Cached text embeddings}} \\
\mwmsplus (Ours) & 12 & 97.0 & 8.1 & 10.85 \\
VPP~\cite{hu2024video} & 10 & 96.4 & 10.5 & 5.56 \\
\midrule
\multicolumn{5}{@{}l}{\textit{(b) Text encoded at every plan}} \\
\mwmsplus (Ours) & 12 & 136.5 & 11.4 & 21.43 \\
VPP~\cite{hu2024video} & 10 & 104.2 & 11.2 & 5.56 \\
FLOWER~\cite{reuss2025flower} & 10 & 156.4 & 16.8 & 3.76 \\
AVA-VLA~\cite{xiao2025avavla} & 8 & 147.2 & 18.5 & 14.85 \\
GeomVLA~\cite{xiong2026geomvla} & 10 & 310.6 & 31.1 & 5.68 \\
\bottomrule
\end{tabular}

\end{table}

\subsection{Real-world manipulation}
\label{sec:exp-real}
\begin{figure}[t]
\centering
\includegraphics[height=0.365\columnwidth]{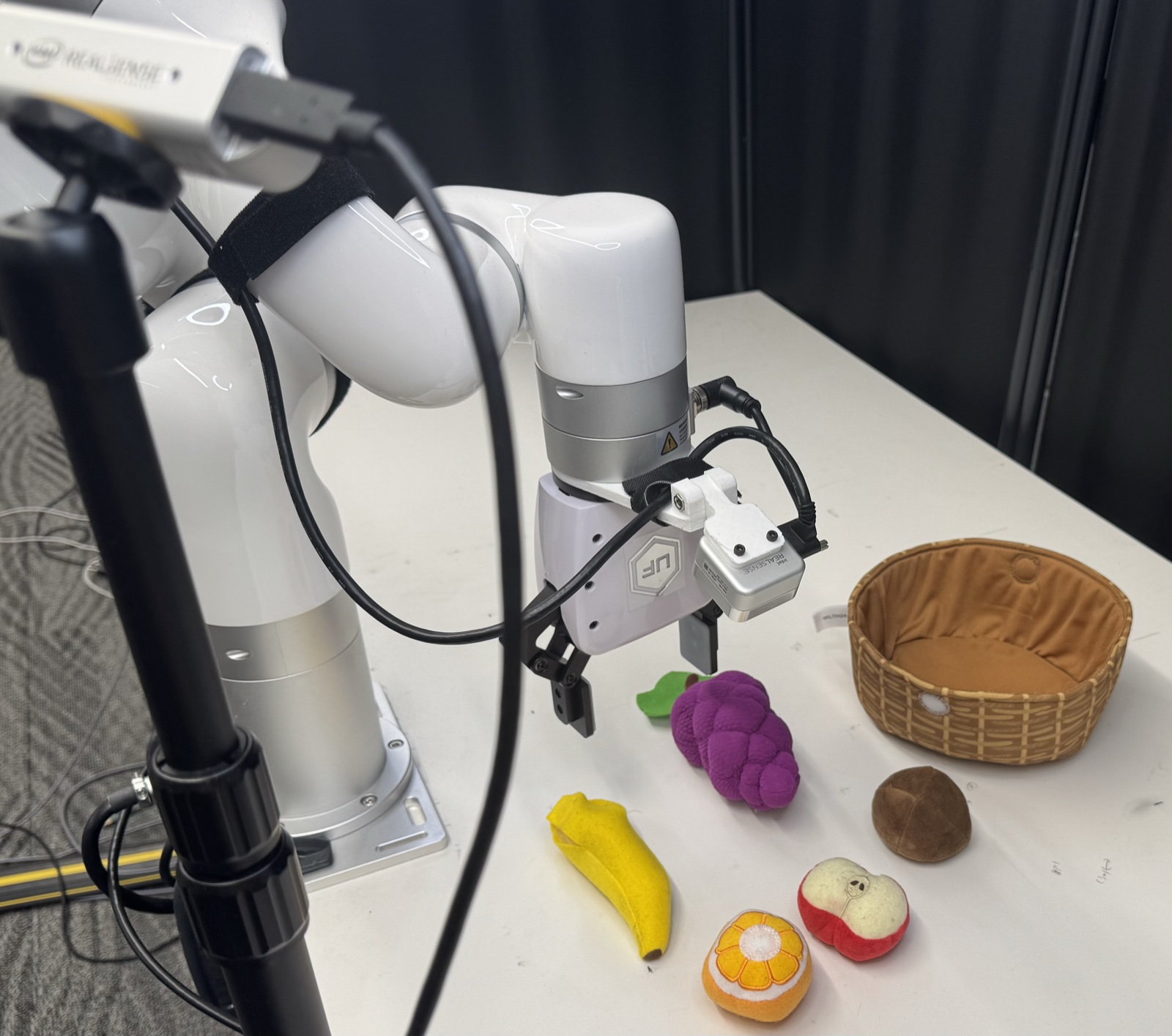}\hfill
\includegraphics[height=0.365\columnwidth]{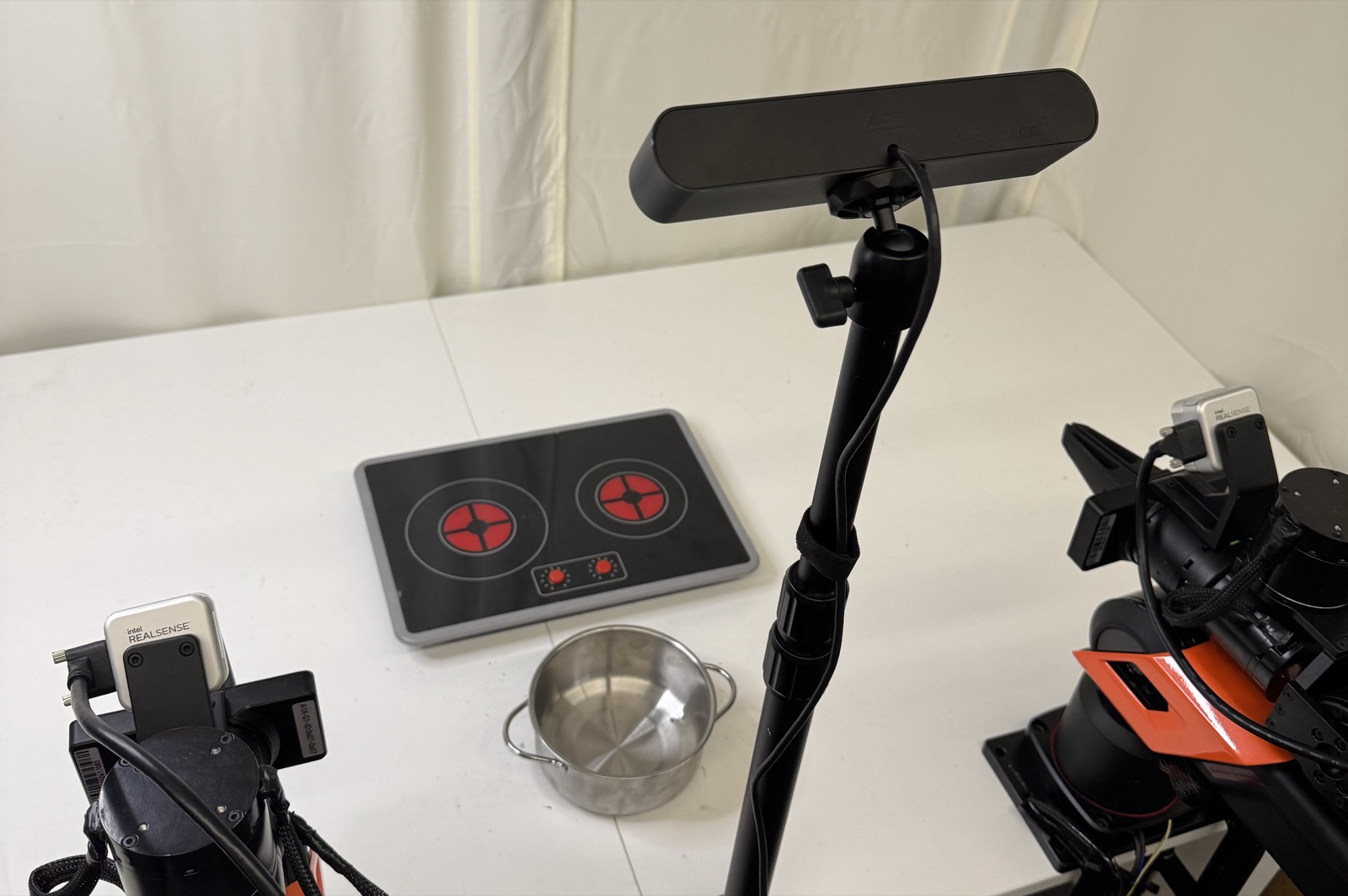}
\caption{\textbf{Real-world robots.}
Left: single-arm xArm7 with a static and a wrist camera, used for fruit packing and alignment.
Right: bimanual Galaxea A1X with a static camera and two wrist cameras, used to move a pot onto the left stove burner.}
\label{fig:exp-realworld-robots}
\end{figure}

\begin{figure*}[tp]
\centering
\includegraphics[width=\textwidth]{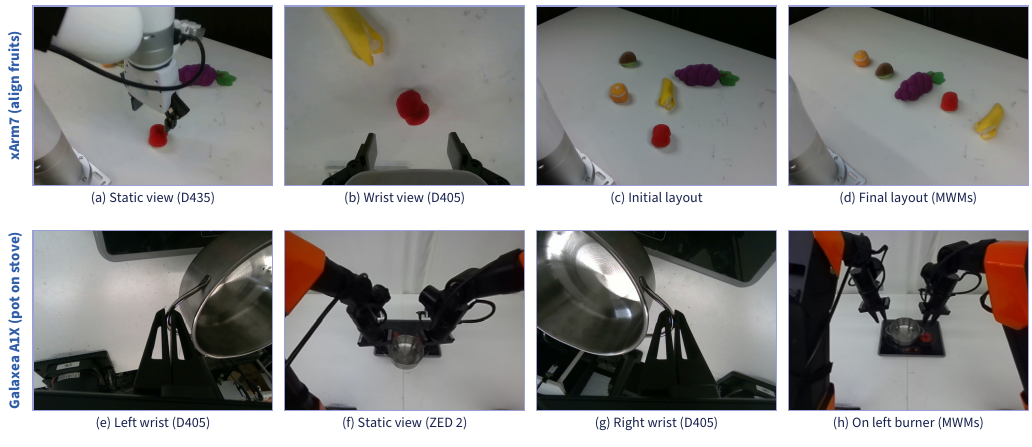}
\caption{\textbf{Camera views and rollout snapshots.}
Top row (xArm7 fruit alignment): (a) static RealSense D435 view and (b) wrist RealSense D405 view during grasping, with static views of (c) a randomized initial layout and (d) the aligned final layout produced by \mwms (mean error 0.90~cm).
Bottom row (Galaxea A1X pot on stove): (e) left wrist D405, (f) static ZED~2, and (g) right wrist D405 views during bimanual grasping and transfer, with (h) the final placement on the left burner produced by \mwms (error 1.72~cm).}
\label{fig:exp-realworld-views}
\end{figure*}

We evaluate \mwms on three real-world tasks with two robots.
A single-arm xArm7 packs fruit toys into a basket and aligns them on a table.
A bimanual Galaxea A1X moves a pot onto a stove burner.
\Cref{fig:exp-realworld-robots} shows both robots, and \cref{fig:exp-realworld-views} shows their camera views.

\noindent\textbf{Setup.}
\Cref{tab:exp-realworld-setup} summarizes the robots, cameras, action spaces, and image grids.
All learned policies observe only RGB images, the task instruction, and robot proprioception.
Although the cameras also measure depth, the policies do not read it.
On each task, we compare \mwms with RGB world models trained on the same demonstrations.
On fruit alignment and the bimanual task, we also compare with a fine-tuned $\pi_{0.5}$~\cite{intelligence2025pi} baseline.
RGB world models and \mwms start from Wan2.2-TI2V-5B without additional pretraining, and predict RGB-only and multimodal futures, respectively.
Both use the same \expert and continued backbone-LoRA adaptation.
A scripted pipeline collects all demonstrations, using SAM~3 to detect objects from top-down views.
\Suppref{sec:supp-realworld} gives the data and training details.

\begin{table*}[t]
\centering
\caption{\textbf{Summary of real-world manipulation tasks.}
All learned policies use only RGB visual inputs and proprioception.
View-tiling grids list \mwms\ / RGB world models with $128\times160$-pixel tiles.}
\label{tab:exp-realworld-setup}
\small
\setlength{\tabcolsep}{4pt}
\begin{tabular*}{\textwidth}{@{\extracolsep{\fill}}lllll@{}}
\toprule
Task & Robot & Cameras (RGB input) & Action space (15~Hz) & Image grid (\mwms\ / RGB) \\
\midrule
Fruit packing and alignment & xArm7 (1 arm) & Static D435, wrist D405 & 7-DoF TCP vel.\ + grip. & $2\times3$ / $1\times2$ \\
Pot on stove & A1X (2 arms) & Static ZED~2, $2\times$ D405 & 14-DoF joint + grip. & $3\times3$ / $1\times3$ \\
\bottomrule
\end{tabular*}
\end{table*}

\renewcommand{\dblfloatpagefraction}{0.7}

\begin{figure*}[tp]
\centering
\includegraphics[width=\textwidth]{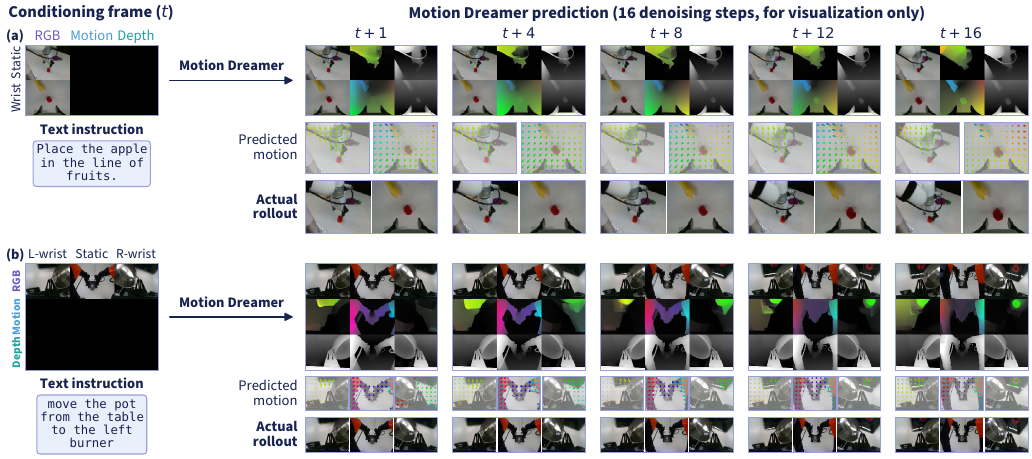}
\caption{\textbf{\dreamer predictions during real-world rollouts.}
(a) xArm7 fruit alignment with a $2\times3$ image grid (static and wrist rows; RGB, dense pixel motion, and relative depth columns).
(b) Galaxea A1X pot on stove with a $3\times3$ image grid (RGB, dense pixel motion, and relative depth rows; left-wrist, static, and right-wrist columns).
Left: the current RGB conditioning frame, with black motion and depth tiles.
Top right: stage~1 predictions at five future steps; brighter depth denotes closer.
Middle right: directions recovered from the predicted motion tiles, shown on faded predicted RGB.
Bottom right: recorded RGB views after the same numbers of executed actions.
Predictions are decoded with sixteen denoising steps for visualization; the policy uses single-pass DiT features and decodes no video.
More examples appear in \cref{fig:supp-realworld-rollouts,fig:supp-a1x-rollouts}.}
\label{fig:exp-realworld-rollouts}
\end{figure*}

\noindent\textbf{Fruit packing.}
The xArm7 puts five fruit toys into a basket in a fixed order: apple, orange, banana, kiwi, and grapes.
Each fruit receives one instruction, such as ``put the apple into the basket'', and up to 900 control steps (60~s at 15~Hz).
An operator judges each placement, and an episode stops at the first failure.
We report the number of fruits packed per episode (at most five), the total over all episodes, and the number of episodes that pack all five.
Each policy runs ten episodes with matched initial fruit layouts and basket positions.

\begin{table}[t]
\centering
\caption{\textbf{Real-world fruit packing with xArm7.}
Packed counts consecutive fruits placed before the first failure (at most five); means and sample standard deviations cover ten episodes.}
\label{tab:exp-realworld}
\small
\setlength{\tabcolsep}{3pt}
\begin{tabular*}{\columnwidth}{@{\extracolsep{\fill}}lccc@{}}
\toprule
Method & \shortstack{Packed $\uparrow$\\(max. 5)} & Fruits $\uparrow$ & All five $\uparrow$ \\
\midrule
\textcolor{paperRGB}{RGB world models} & \result{1.70}{1.34} & 17/50 & 0/10 \\
\textcolor{paperPlotPrimary}{\mwms} & \result{3.30}{1.83} & 33/50 & 4/10 \\
\bottomrule
\end{tabular*}
\end{table}

\noindent\textbf{Fruit alignment.}
The xArm7 arranges five scattered fruit toys into a line of five target slots spaced 12~cm apart (\cref{fig:exp-realworld-views}c--d).
Each episode issues one prompt per fruit, such as ``Place the apple in the line of fruits.'', with up to 60~s per fruit.
After all five prompts, a top-down image detects the toys and assigns each to a distinct slot by minimum total distance.
Mean error averages the five fruit-to-slot distances, which start at about 12.4~cm.
We also count fruits within 2~cm of their slots, the acceptance tolerance used during data collection.
Each policy runs on the same ten fixed layouts with automatic resets.

\begin{table}[t]
\centering
\caption{\textbf{Real-world fruit alignment with xArm7 (ten fixed layouts).}
Mean error and fruits within 2~cm are averaged per episode, with sample standard deviations; totals are out of 50 fruits.}
\label{tab:exp-realworld-align}
\small
\setlength{\tabcolsep}{3pt}
\begin{tabular*}{\columnwidth}{@{\extracolsep{\fill}}lccc@{}}
\toprule
Method & \shortstack{Mean error $\downarrow$\\(cm)} & \shortstack{Fruits $\le 2$~cm $\uparrow$\\(per ep. / total)} & \shortstack{All five $\uparrow$\\$\le 2$~cm} \\
\midrule
\textcolor{paperRGB}{RGB world models} & \result{5.19}{4.40} & \result{2.80}{1.62} (28/50) & 0/10 \\
\textcolor{paperPlotPrimary}{\mwms} & \result{4.74}{3.86} & \result{3.20}{1.32} (32/50) & 0/10 \\
\midrule
$\pi_{0.5}$ & \result{3.87}{3.70} & \result{2.90}{1.79} (29/50) & 2/10 \\
\bottomrule
\end{tabular*}
\end{table}

\noindent\textbf{Bimanual pot on stove.}
The two A1X arms grasp both thin wire handles of a pot, lift it, and place it on the left burner (\cref{fig:exp-realworld-views}e--h).
Each of ten trials runs for up to 120~s, executing 12 actions per replanning step.
Scoring is automatic: top-down detection must find the pot on the left burner within 4~cm horizontally and 2.5~cm in rim height.

\begin{table}[t]
\centering
\caption{\textbf{Real-world bimanual pot-on-stove transfer with Galaxea A1X.}
Successes over ten trials, scored automatically by horizontal (4~cm) and height (2.5~cm) tolerances.}
\label{tab:exp-realworld-a1x}
\small
\setlength{\tabcolsep}{3pt}
\begin{tabular*}{\columnwidth}{@{\extracolsep{\fill}}lcc@{}}
\toprule
Method & \shortstack{Successes $\uparrow$\\(of 10)} & \shortstack{Success rate $\uparrow$\\(\%)} \\
\midrule
\textcolor{paperRGB}{RGB world models} & 0/10 & 0 \\
\textcolor{paperPlotPrimary}{\mwms} & 3/10 & 30 \\
\midrule
$\pi_{0.5}$ & 1/10 & 10 \\
\bottomrule
\end{tabular*}
\end{table}

\noindent\textbf{\mwms outperform RGB world models on all three tasks.}
In fruit packing, \mwms pack nearly twice as many fruits as RGB world models (33 vs.\ 17) and pack all five in 4 of 10 episodes (\cref{tab:exp-realworld}).
On the same layouts, \mwms pack more fruits in six episodes, tie in three, and pack fewer in one.
Half of the RGB-world-model episodes end at the second fruit, the orange.
In fruit alignment, \mwms reach lower mean error and place more fruits within 2~cm (\cref{tab:exp-realworld-align}).
In the bimanual task, \mwms achieve the highest success rate (3 of 10 trials), whereas RGB world models complete no transfers (\cref{tab:exp-realworld-a1x}).
These results show that the benefit of motion and depth prediction carries over from simulation to real single-arm and bimanual robots.

\noindent\textbf{Comparison with $\pi_{0.5}$.}
Pretrained on large-scale cross-embodiment robot data, $\pi_{0.5}$ remains strong on single-arm manipulation.
In fruit alignment, $\pi_{0.5}$ reaches lower mean error and 2 of 10 all-five episodes, whereas \mwms---adapted from Wan2.2-TI2V-5B without extra robot pretraining---place more fruits overall within the 2~cm tolerance (32/50 vs.\ 29/50).
On the bimanual task, \mwms outperform $\pi_{0.5}$ (3/10 vs.\ 1/10), which usually misses a thin handle or releases the pot short of the burner.
High-precision bimanual manipulation remains a challenging setting across policies.

\begin{figure*}[t]
\centering
\begin{minipage}[t]{\columnwidth}
\vspace{0pt}
\centering
\includegraphics{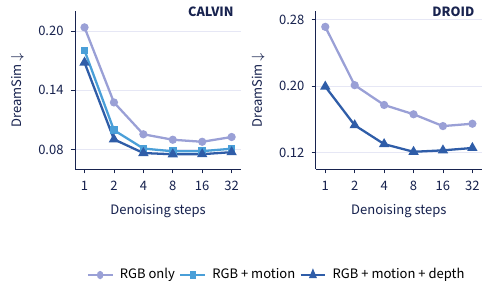}
\captionof{figure}{\textbf{RGB quality versus denoising steps.}
Lower DreamSim is better; \suppref{tab:supp-dreamsim-steps} lists the values.}
\label{fig:exp-video-rgb}
\end{minipage}\hfill
\begin{minipage}[t]{\columnwidth}
\vspace{0pt}
\centering
\captionof{table}{\textbf{Direct prediction versus extraction from RGB.}
PSNR (dB) of motion and depth images; From RGB extracts them from RGB-only predictions.
M and D denote motion and depth targets.}
\label{tab:exp-video-targets}
\small
\setlength{\tabcolsep}{6pt}
\renewcommand{\arraystretch}{1.08}
\begin{tabular*}{\linewidth}{@{\extracolsep{\fill}}lcc@{}}
\toprule
Prediction & Motion$\uparrow$ & Depth$\uparrow$ \\
\midrule
\multicolumn{3}{@{}l}{\emph{CALVIN}} \\
From RGB & 18.88 & 8.92 \\
RGB+M & \textbf{20.03} & -- \\
RGB+M+D & 19.96 & \textbf{20.58} \\
\midrule
\multicolumn{3}{@{}l}{\emph{DROID}} \\
From RGB & 17.26 & 18.06 \\
RGB+M+D & \textbf{17.41} & \textbf{19.92} \\
\bottomrule
\end{tabular*}

\end{minipage}
\end{figure*}

\noindent\textbf{Predictions during real-world control.}
\Cref{fig:exp-realworld-rollouts} shows \dreamer predictions at one replanning point on each robot, next to the recorded camera views.
On the xArm7, the predicted RGB and motion tiles follow the arm as it moves to grasp the apple.
On the A1X, the predictions stay consistent across all three cameras as both arms place the pot onto the burner.
\Suppref{sec:supp-realworld-rollouts} gives more examples from both robots.

\subsection{Prediction quality of the \dreamer}
\label{sec:exp-prediction}

We finally test whether the additional prediction targets, dense pixel motion and relative depth, also improve RGB prediction by the \dreamer.
We train separate stage~1 checkpoints on CALVIN ABC and on a DROID~\cite{khazatsky2024droid} subset, and predict sixteen future frames from the conditioning frame on their validation sets.
We measure RGB quality with DreamSim~\cite{fu2023dreamsim} and motion and depth quality with PSNR; \suppref{sec:supp-prediction} gives the evaluation protocol.

\noindent\textbf{Multimodal prediction improves RGB quality.}
Adding motion and depth targets lowers RGB DreamSim at every denoising budget on both datasets (\cref{fig:exp-video-rgb}).
With only four denoising steps, the full model already outperforms RGB-only prediction with sixteen steps.

\noindent\textbf{Direct prediction outperforms extraction from RGB.}
Predicting motion and depth directly yields higher PSNR than applying RAFT~\cite{teed2020raft} and Video Depth Anything~\cite{chen2025video} to RGB-only predictions on both datasets (\cref{tab:exp-video-targets}).

\section{Conclusion}
\label{sec:conclusion}

We presented Motion World Models (\mwms), which adapt a pretrained video model to predict future RGB, dense pixel motion, and relative depth for robot control.
View tiling shares one backbone across targets, while the \expert learns discrete action chunks jointly with the backbone LoRA.
\mwms achieve strong control performance, and motion and depth targets also improve RGB prediction.

\section{LLM Usage Statement}
We used OpenAI Codex, Claude Code, and Google Antigravity as assistants under the authors' supervision.
They helped implement parts of the code, find and filter related work, draft parts of the implementation descriptions, verify reported results against the raw evaluation records, and polish the writing and grammar.
Claude Code with Opus 5 and 5.5 also semi-autonomously searched over \expert design options to improve performance on CALVIN, with the authors setting and supervising the search directions (\suppref{sec:supp-agent-search}).
The research ideas came from the authors, who reviewed all released code, text, results, and literature selections and take full responsibility for this work.

\section*{Acknowledgments}
This research was financially supported by the Ministry of Trade, Industry, and Energy (MOTIE), Korea, under the ``Global Industrial Technology Cooperation Center (GITCC) program'' supervised by the Korea Institute for Advancement of Technology (KIAT) (Task No. P0028420).
This research was supported by the National Research Council of Science \& Technology (NST) grant by the Korea government (MSIT) (No. GTL25041-000).

\bibliographystyle{ieeenat_fullname}
\bibliography{main}

\clearpage
\appendix
\setcounter{page}{1}
\renewcommand{\thepage}{S\arabic{page}}
\setcounter{table}{0}
\setcounter{figure}{0}
\setcounter{equation}{0}
\renewcommand{\thetable}{S\arabic{table}}
\renewcommand{\thefigure}{S\arabic{figure}}
\renewcommand{\theequation}{S\arabic{equation}}
\renewcommand{\theHtable}{supp.\arabic{table}}
\renewcommand{\theHfigure}{supp.\arabic{figure}}
\renewcommand{\theHequation}{supp.\arabic{equation}}
\maketitlesupplementary

\noindent\Cref{sec:supp-realworld} gives real-world setups, training details, per-episode results, and qualitative rollouts on xArm7 and Galaxea A1X.
\Cref{sec:supp-calvin} covers CALVIN implementation, evaluation, \mwmsplus ablations, agent-assisted search, and qualitative rollouts.
\Cref{sec:supp-prediction} details the video prediction protocol, DROID view tiling, and DreamSim breakdowns.
\Cref{sec:supp-raw-calvin} lists the raw per-seed CALVIN scores and execution-horizon values.

\section{Real-world experiment details}
\label{sec:supp-realworld}

This section gives the robot setups, data, training, and per-episode results for the real-world tasks in \cref{sec:exp-real}.
It also shows \dreamer predictions during physical rollouts on both robots.

\subsection{Robot setups and data collection}
\label{sec:supp-realworld-setup}

\noindent\textbf{Single-arm xArm7 platform.}
Fruit packing and fruit alignment use a 7-DoF xArm7 arm with a parallel-jaw gripper (\cref{fig:exp-realworld-robots}, left).
Visual observations come from a static Intel RealSense D435 overlooking the tabletop and a wrist-mounted Intel RealSense D405 (\cref{fig:exp-realworld-views}a--b).
Although both are stereo cameras, all learned policies use only their RGB images.
Policies run at 15~Hz and output 7D actions: base-frame end-effector velocity and gripper opening.
Proprioception is 14D, combining end-effector pose, joint angles, and gripper state.

\noindent\textbf{xArm7 data.}
An automated pipeline detects five fruit toys (apple, banana, grapes, kiwi, and orange) from top-down views with SAM~3.
It then runs scripted pick-and-place trajectories for lifting, basket placement, basket removal, and alignment.
Each alignment rollout arranges all five scattered toys into a straight line of five evenly spaced target slots ($12\,\text{cm}$ spacing; \cref{fig:exp-realworld-views}c--d).
We split alignment rollouts into per-fruit clips with prompts of the form ``Place the \emph{fruit} in the line of fruits.''
The alignment policies use 6,751 clips at 15~Hz: 4,622 per-fruit alignment clips and 2,129 lifting clips.
The packing policies use a larger multitask set of 8,770 clips.
It contains the same 4,622 alignment moves, 2,109 basket-placement clips that lift a fruit and put it into the basket, and 2,039 clips that take a fruit out of the basket.
Each packing clip covers the grasp, the release, and the lift after it, and idle frames are not used as training windows.
Basket-placement prompts take the form ``put the \emph{fruit} into the basket.''

\noindent\textbf{Bimanual Galaxea A1X platform.}
Two 6-DoF Galaxea A1X arms with parallel-jaw grippers face a tabletop and a two-burner stove (\cref{fig:exp-realworld-robots}, right).
A static ZED~2 camera and two wrist-mounted RealSense D405 cameras observe the workspace (\cref{fig:exp-realworld-views}e--g).
As on xArm7, learned policies use only RGB images; depth is used only for collection and scoring.
Policies run at 15~Hz and output 14D absolute joint and gripper targets (seven per arm), interpolated to 200~Hz by a low-level controller.
Proprioception gives the 14 measured joint and gripper angles.

\noindent\textbf{Pot-on-stove data.}
The robot must grasp both thin wire handles of a pot, lift it off the table, and place it on the left burner.
An automated pipeline locates the handles and burner with SAM~3 and depth, then runs scripted transfers prompted with ``move the pot from the table to the left burner''.
We collected 376 episodes at 15~Hz and trimmed idle segments to obtain 397 clips (374 training, 23 validation).

\subsection{Training details}
\label{sec:supp-realworld-training}

\Cref{tab:exp-realworld-setup} lists the view-tiling layouts for each task.
RGB world models and \mwms are trained on the same demonstrations for each task, as is $\pi_{0.5}$~\cite{intelligence2025pi} on fruit alignment and pot on stove.

\noindent\textbf{\mwms and RGB world models.}
Both video-model policies follow \cref{sec:method}, starting from Wan2.2-TI2V-5B with rank-32 LoRA and no extra pretraining.
Stage~1 computes dense pixel motion with RAFT-large and relative depth with Video Depth Anything~\cite{chen2025video}.
We adapt the DiT on 17-frame tiled clips (stride~4, learning rate $10^{-4}$).
On xArm7, stage~1 uses the alignment and lifting clips.
Stage~2 extracts block-29 DiT features at $\tau=1000$ in a single pass.
We jointly train the six-layer \expert (width 768, 12 heads, 17-step chunks, 256 bins, MLP projection) and the continued rank-32 LoRA for two epochs.
Training uses batch size 64, head learning rate $3\times10^{-4}$, LoRA learning rate $10^{-4}$, EMA decay 0.999, and seed 242.
For packing, stage~2 continues the xArm7 stage-1 LoRA on the 8,770-clip multitask set.
We evaluate the EMA weights of the checkpoint with the lowest validation action MSE.

\noindent\textbf{$\pi_{0.5}$ baseline.}
We fine-tune $\pi_{0.5}$ from \texttt{pi05\_base} with rank-32 LoRA ($\alpha=32$) on both the VLM and action expert.
Training uses batch size 32, learning rate $10^{-4}$, action horizon 16, and seed 242.
For alignment and the pot-on-stove task, it uses the same splits as the video-model policies.

\subsection{Per-episode results}
\label{sec:supp-realworld-results}

\noindent\textbf{Fruit packing (xArm7).}
\Cref{tab:supp-realworld-trials} lists the fruits packed in each episode of \cref{tab:exp-realworld}.
Episodes with the same index share the initial fruit layout, with initial basket positions matched across policies within 0.2--1.6~cm in nine episodes and 2.3~cm in one.
Across these layouts, \mwms pack more fruits in six episodes, tie in three, and pack fewer in one, nearly doubling the total fruits packed (33/50 vs.\ 17/50).
\Cref{tab:supp-realworld-pack-fruits} breaks down success by fruit.
RGB world models place the orange in only 4 of 9 attempts, while \mwms place it in 8 of 9.

\begin{table}[t]
\centering
\captionsetup{skip=4pt}
\caption{\textbf{Individual xArm7 fruit packing episodes.}
Entries count fruits packed before the first failure (at most five); the failed fruit is in parentheses.}
\label{tab:supp-realworld-trials}
\small
\renewcommand{\arraystretch}{0.92}
\setlength{\tabcolsep}{4pt}
\begin{tabular*}{\columnwidth}{@{\extracolsep{\fill}}lcc@{}}
\toprule
Ep. & \textcolor{paperRGB}{RGB world models} & \textcolor{paperPlotPrimary}{\mwms} \\
\midrule
0 & 1 (orange) & 5 \\
1 & 1 (orange) & 1 (orange) \\
2 & 4 (grapes) & 3 (kiwi) \\
3 & 1 (orange) & 5 \\
4 & 1 (orange) & 4 (grapes) \\
5 & 2 (banana) & 5 \\
6 & 4 (grapes) & 5 \\
7 & 1 (orange) & 3 (kiwi) \\
8 & 2 (banana) & 2 (banana) \\
9 & 0 (apple) & 0 (apple) \\
\midrule
Mean & \result{1.70}{1.34} & \result{3.30}{1.83} \\
\bottomrule
\end{tabular*}
\vspace{-6pt}
\end{table}

\begin{table}[t]
\centering
\captionsetup{skip=4pt}
\caption{\textbf{Per-fruit packing success on xArm7.}
Successful placements out of attempts; a fruit is attempted only if all earlier fruits in the episode succeeded.}
\label{tab:supp-realworld-pack-fruits}
\small
\renewcommand{\arraystretch}{0.92}
\setlength{\tabcolsep}{3pt}
\begin{tabular*}{\columnwidth}{@{\extracolsep{\fill}}lccccc@{}}
\toprule
Method & Apple & Orange & Banana & Kiwi & Grapes \\
\midrule
\textcolor{paperRGB}{RGB world models} & 9/10 & 4/9 & 2/4 & 2/2 & 0/2 \\
\textcolor{paperPlotPrimary}{\mwms} & 9/10 & 8/9 & 7/8 & 5/7 & 4/5 \\
\bottomrule
\end{tabular*}
\vspace{-6pt}
\end{table}

\noindent\textbf{Fruit alignment (xArm7).}
In each episode, the robot executes five rollouts in sequence, one per fruit prompt, and returns to the home pose with an open gripper between fruits.
Each fruit rollout runs for up to 60~s (900 steps at 15~Hz).
$\pi_{0.5}$ executes its full 16-step chunk per replanning step, and both \mwms and RGB world models execute their full 17-step chunk.
All three policies substantially reduce alignment error from the $\approx\!12.4$~cm starting layouts (\cref{tab:exp-realworld-align}).
\Cref{tab:supp-realworld-align-fruits} breaks down the final distances by fruit across the ten layouts.
\mwms reach the lowest error and highest 2~cm accuracy on apple (\result{1.94}{3.56}~cm, 9/10) and kiwi (\result{1.95}{3.47}~cm, 9/10).
Banana has the largest mean error for all three policies.
Grapes are also difficult for \mwms, with one of ten placements within 2~cm.

\begin{table}[t]
\centering
\captionsetup{skip=4pt}
\caption{\textbf{Per-fruit alignment error on xArm7 (ten fixed layouts).}
Mean $\pm$ sample standard deviation of final distance to the assigned target slot (cm) and count within the 2~cm tolerance (out of ten) for each fruit in \cref{tab:exp-realworld-align}.}
\label{tab:supp-realworld-align-fruits}
\footnotesize
\renewcommand{\arraystretch}{0.92}
\setlength{\tabcolsep}{1.8pt}
\begin{tabular*}{\columnwidth}{@{\extracolsep{\fill}}lcccccc@{}}
\toprule
& \multicolumn{2}{c}{$\pi_{0.5}$} & \multicolumn{2}{c}{\textcolor{paperRGB}{RGB \wms}} & \multicolumn{2}{c}{\textcolor{paperPlotPrimary}{\mwms}} \\
\cmidrule(lr){2-3}\cmidrule(lr){4-5}\cmidrule(lr){6-7}
Fruit & Error (cm) $\downarrow$ & $\le 2$ & Error (cm) $\downarrow$ & $\le 2$ & Error (cm) $\downarrow$ & $\le 2$ \\
\midrule
Apple & \result{4.58}{4.83} & 6 & \result{3.38}{4.66} & 7 & \result{1.94}{3.56} & 9 \\
Banana & \result{4.86}{4.14} & 2 & \result{6.78}{7.48} & 5 & \result{7.68}{10.02} & 6 \\
Grapes & \result{4.50}{5.28} & 5 & \result{5.93}{4.73} & 3 & \result{7.28}{5.39} & 1 \\
Kiwi & \result{3.00}{4.65} & 8 & \result{5.81}{9.25} & 6 & \result{1.95}{3.47} & 9 \\
Orange & \result{2.40}{3.35} & 8 & \result{4.06}{6.92} & 7 & \result{4.86}{7.68} & 7 \\
\bottomrule
\end{tabular*}
\vspace{-6pt}
\end{table}

\noindent\textbf{Pot on stove (Galaxea A1X).}
Each policy runs at 15~Hz and executes 12 actions per replanning step with a low-pass joint filter (0.2~s time constant).
After each rollout, top-down detection must confirm two consistent pot detections on the left burner.
\mwms place the pot within 1.7~cm, 2.5~cm, and 2.5~cm of the left burner center in their three successes, with verified resting height, outperforming $\pi_{0.5}$ (1/10) and RGB world models (0/10).
Failed trials of $\pi_{0.5}$ and RGB world models typically miss one of the thin wire handles or release the pot short of the burner.
The thin handles leave little margin for error, and the parallel-jaw grippers can slip or miss a handle under small pose offsets.

\begin{figure*}[p]
\centering
\includegraphics[width=\textwidth]{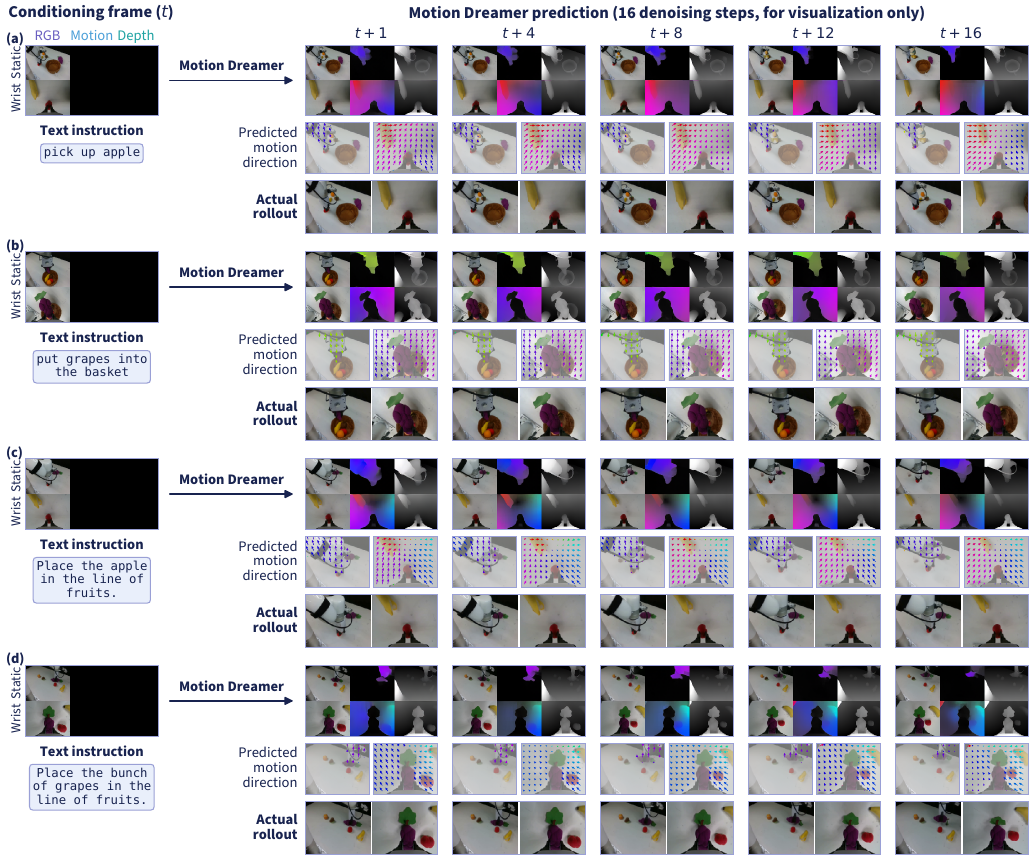}
\caption{\textbf{\dreamer predictions during real-world xArm7 rollouts.}
Four replanning points spanning fruit packing (a--b) and fruit alignment (c--d), conditioned on static (top row) and wrist (bottom row) RGB observations.
Top right: $2\times3$ predictions (RGB, dense pixel motion, and native relative depth, where brighter denotes closer) decoded with sixteen denoising steps for visualization only.
Middle right: motion directions recovered from the predicted motion tiles overlaid on faded predicted RGB.
Bottom right: recorded static and wrist RGB views at the corresponding action offsets during the physical rollouts.}
\label{fig:supp-realworld-rollouts}
\end{figure*}

\subsection{Qualitative closed-loop rollouts}
\label{sec:supp-realworld-rollouts}

\begin{figure*}[p]
\centering
\includegraphics[width=\textwidth]{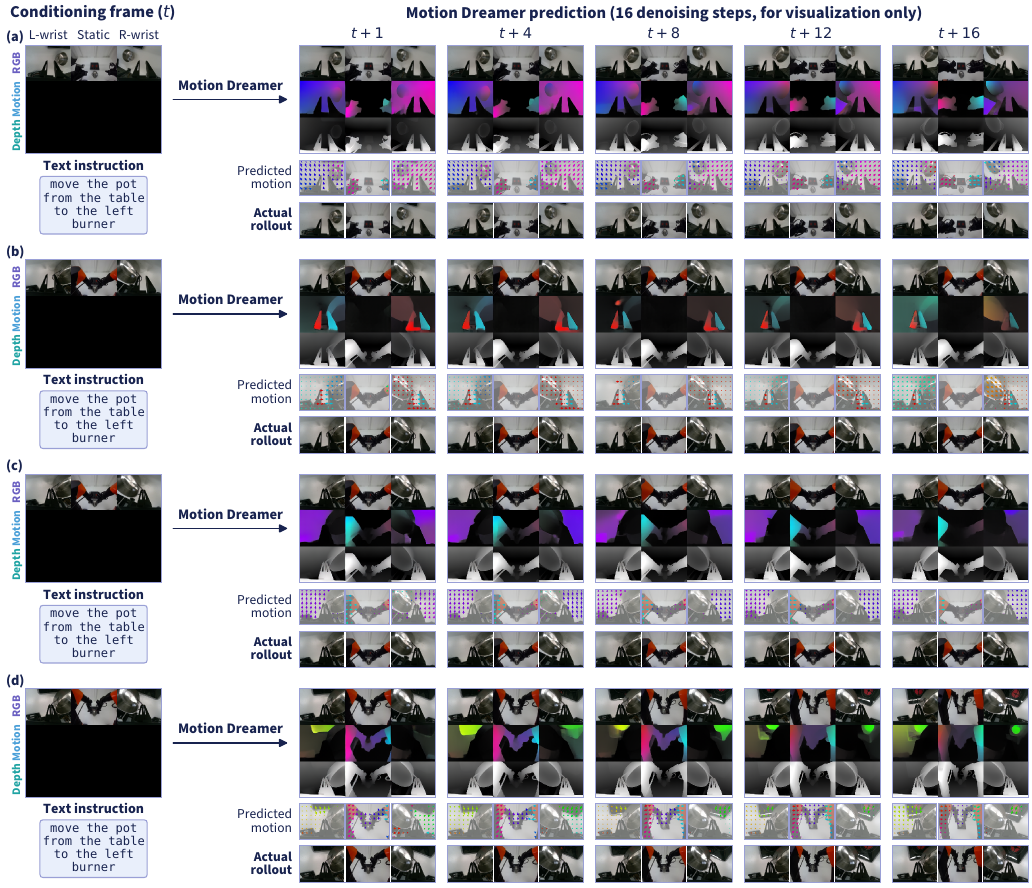}
\caption{\textbf{\dreamer predictions during a real-world Galaxea A1X bimanual rollout.}
Four phases from a successful transfer of the pot onto the left stove burner: (a) approaching the wire handles, (b) closing both grippers onto the handles, (c) lifting the pot from the table, and (d) placing it onto the left burner.
Top right: intact $3\times3$ predictions (RGB, dense pixel motion, and native relative depth rows across left-wrist, static, and right-wrist columns; brighter depth denotes closer) decoded with sixteen denoising steps for visualization only.
Middle right: recovered motion directions overlaid on faded predicted RGB.
Bottom right: recorded RGB views from all three cameras at the corresponding action offsets.}
\label{fig:supp-a1x-rollouts}
\end{figure*}

We decode stage-1 \dreamer predictions with sixteen denoising steps at selected replanning points of physical closed-loop rollouts.
All depth tiles display native relative depth (brighter denotes closer); decoding is solely for visualization, while the deployed policies use single-pass DiT features.
\Cref{fig:supp-realworld-rollouts} shows four xArm7 rollouts across fruit packing and alignment.
\Cref{fig:supp-a1x-rollouts} shows four stages of a successful Galaxea A1X transfer: approaching, grasping, lifting, and placing the pot on the burner.
On both robots, the predicted RGB, dense pixel motion, and relative depth tiles track the subsequent physical observations closely.

\clearpage
\section{CALVIN experiments}
\label{sec:supp-calvin}

This section covers CALVIN implementation, evaluation protocols, and \mwmsplus design studies.
It also describes our agent-assisted \expert search and shows qualitative closed-loop rollouts.

\subsection{Implementation details}
\label{sec:supp-settings}

\begin{figure*}[t]
\centering
\includegraphics[width=0.76\textwidth]{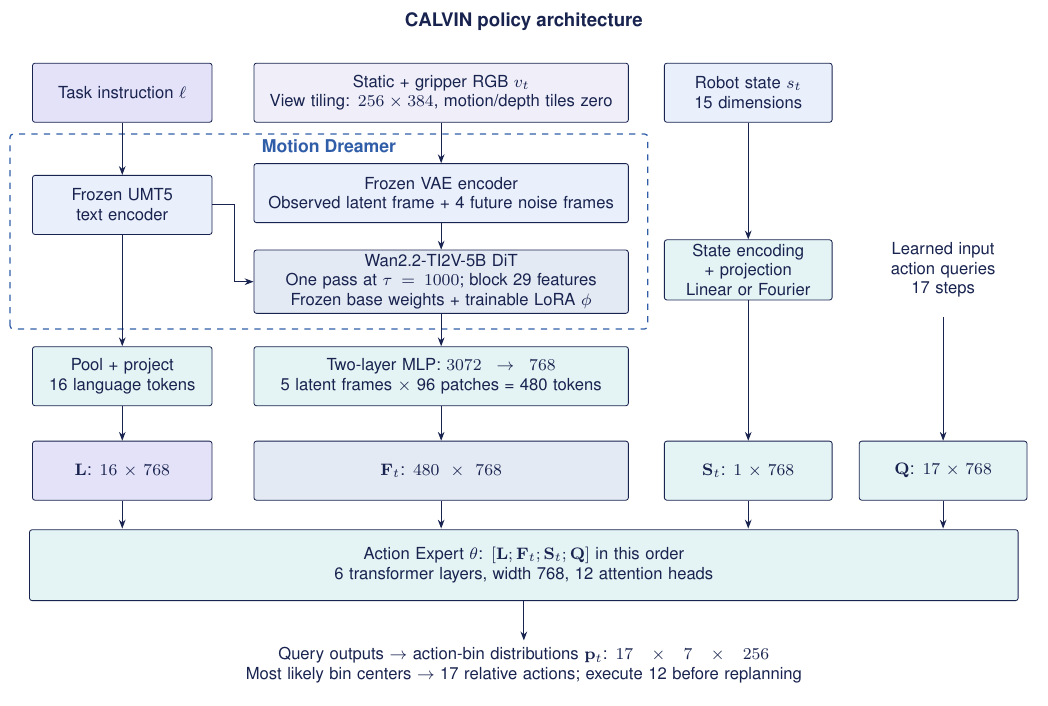}
\caption{\textbf{Detailed CALVIN policy architecture.}
At time step $t$, the policy combines current RGB images $v_t$, instruction $\ell$, and robot state $s_t$.
The \dreamer includes the VAE encoder, UMT5 text encoder, and video DiT.
The \expert input concatenates language tokens $\mathbf{L}$, projected DiT features $\mathbf{F}_t$, a state token $\mathbf{S}_t$, and learned action queries $\mathbf{Q}$, in that order.
Each learned query outputs the predicted action-bin distributions $\mathbf{p}_t$ of one step.
Base \mwms use linear state encoding, while \mwmsplus add Fourier features.
LoRA, projections, and the \expert are adapted through action supervision; the base DiT, VAE, and text encoder stay frozen.}
\label{fig:supp-method-details}
\end{figure*}

\Cref{fig:supp-method-details} shows the CALVIN policy architecture, and \cref{tab:supp-hparams} lists the hyperparameters of the two training stages in \cref{sec:method}.

\noindent\textbf{Data and prediction targets.}
Both stages use only the CALVIN ABC training split.
Stage~1 also uses its unannotated sequences, with the placeholder prompt ``complete the task''.
Each training sample is a 17-frame window with stride one: the conditioning frame and 16 future frames.
View tiling builds a $2\times3$ image grid with static and gripper cameras as rows and RGB, dense pixel motion, and depth as columns.
Each tile has $128\times128$ pixels, giving $256\times384$-pixel tiled frames.
We compute dense pixel motion with RAFT-large and encode it as an HSV-derived RGB map.
Hue encodes direction, and magnitude is normalized per frame.
Depth tiles use the normalized simulator depth.
The conditioning frame has black motion and depth tiles, both in training and at policy inference.

\noindent\textbf{Policy features.}
The \expert reads features from DiT block 29 (the final block) after one forward pass at $\tau=1000$.
The Wan2.2 VAE downsamples spatial dimensions by 16 and compresses 17 frames into five latent frames: the first frame plus four 4-frame groups.
At policy time, the observed RGB tiles fill the first latent frame, and the four future latent frames hold noise.
A two-layer MLP projects the 3,072-dimensional DiT features to the head width, and the policy uses only the VAE encoder.
All \expert inputs share width 768.
They concatenate 16 pooled language tokens, 480 DiT feature tokens ($5\times96$ patches), one state token, and 17 action queries.
Base \mwms keep the future-latent noise constant in training and evaluation.
\mwmsplus resample it at every optimizer step and fix it with seed 42 at validation and inference.

\begin{table*}[tp]
\centering
\caption{\textbf{CALVIN training hyperparameters.}
Stage~1 (multimodal video adaptation) adapts Wan2.2-TI2V-5B with LoRA on tiled clips.
In stage~2 (joint training), both variants continue training this adapter together with the \expert under action supervision; the base model weights stay frozen.
Both stop after 20,000 optimizer steps, but \mwmsplus use a one-cycle cosine learning-rate schedule configured for 40,000 steps, whereas \mwms use a 20,000-step schedule.
LoRA targets the attention projections and both FFN linear layers of every DiT block.
\textcolor{paperPlus}{Blue} entries mark \mwmsplus settings that differ from \mwms.}
\label{tab:supp-hparams}
\footnotesize
\setlength{\tabcolsep}{5pt}
\begin{tabular}{@{}lccc@{}}
\toprule
Setting & Video adaptation (stage~1) & \multicolumn{2}{c}{Joint training (stage~2)} \\
\cmidrule(l){3-4}
 & & \mwms & \textcolor{paperPlus}{\mwmsplus} \\
\midrule
Training data & ABC, all sequences & \multicolumn{2}{c}{ABC, annotated} \\
Trainable parameters & LoRA & \multicolumn{2}{c}{head + LoRA} \\
LoRA rank / target layers & 32 / $q,k,v,o$, FFN & 32, continued & \textcolor{paperPlus}{64 (32 continued + 32 new)} \\
Optimizer & AdamW & \multicolumn{2}{c}{AdamW} \\
Learning rate & $10^{-4}$, constant & \multicolumn{2}{c}{head $3\times10^{-4}$, LoRA $10^{-4}$} \\
Weight decay & 0.01 & \multicolumn{2}{c}{head 0.05, LoRA 0} \\
Optimizer steps & 64,000 & \multicolumn{2}{c}{20,000} \\
Learning-rate schedule & constant & 20,000-step one-cycle cosine & \textcolor{paperPlus}{40,000-step one-cycle cosine} \\
Warm-up & -- & \multicolumn{2}{c}{150 steps} \\
Global batch & 192 & \multicolumn{2}{c}{64} \\
Gradient clipping & -- & \multicolumn{2}{c}{norm 1.0} \\
Precision & bf16 & \multicolumn{2}{c}{bf16 autocast} \\
Feature block / timestep & -- & \multicolumn{2}{c}{29 / $\tau=1000$} \\
\expert & -- & \multicolumn{2}{c}{6 layers, width 768, 12 heads} \\
Action chunk & -- & \multicolumn{2}{c}{17 steps $\times$ 7 dims, 256 bins} \\
State encoding & -- & linear & \textcolor{paperPlus}{4 Fourier bands} \\
Image shifts & -- & none & \textcolor{paperPlus}{4 px static, 2 px gripper} \\
Consistency weight $\lambda$ & -- & 0 & \textcolor{paperPlus}{1} \\
Future-latent noise in training & -- & constant & \textcolor{paperPlus}{resampled} \\
EMA / validation interval & -- & \multicolumn{2}{c}{0.999 / 2,000 steps} \\
\bottomrule
\end{tabular}

\end{table*}

\noindent\textbf{Checkpoint selection.}
We keep a float32 exponential moving average (EMA) of both the \expert and the backbone LoRA.
It updates after every optimizer step with decay $\beta_k=\min(0.999,(1+k)/(10+k))$, where $k$ counts optimizer steps.
Every 2,000 steps, we compare the current and EMA weights by action MSE on 960 fixed validation windows.
The MSE averages over all 17 predicted steps and seven dimensions, after mapping gripper outputs to $\{-1,1\}$.
We save whichever pair has the lower MSE.
Per seed, \emph{min~val.} is the saved pair with the lowest MSE over the run, and \emph{last} is the one saved at the final step.
Ablations report the mean and sample standard deviation of each rule over seeds 242, 777, and 31337.

\noindent\textbf{Selected checkpoints.}
\Cref{tab:exp-calvin} reports the best evaluated checkpoint for each variant, while multi-seed statistics appear in \cref{tab:exp-modalities} and \cref{sec:supp-raw-calvin}.
Base \mwms use the min~val. checkpoint of seed 242, an EMA pair at step 8,000 that scores 4.625.
\mwmsplus use the EMA pair of seed 31337 at step 16,000, which scores 4.743.

\subsection{Evaluation protocol}
\label{sec:supp-protocols}

All closed-loop results follow the standard CALVIN ABC$\rightarrow$D long-horizon protocol, and every reported evaluation contains all 1,000 chain records.

\noindent\textbf{Policy execution.}
The policy predicts a 17-step action chunk, executes the first twelve actions, and then replans from the new observation.
The gripper command is $+1$ if its predicted value is positive and $-1$ otherwise.
Each executed action comes directly from the current chunk.
In contrast, temporal ensembling replans at every step and averages overlapping chunks.
This smooths motion but requires one policy pass per executed action.
\Cref{sec:exp-ablation-sys1} (\cref{fig:exp-horizon}) varies the number of executed actions.

\noindent\textbf{Reproducibility.}
Each chain uses a fresh simulator and seeds all random number generators from the evaluation seed and the chain index.
GPU kernels run in deterministic mode, and each chain record stores a hash of all executed actions.
We evaluate our policies on NVIDIA RTX A5000 GPUs.
Re-running \mwmsplus on an RTX A5000 reproduces all 1,000 action hashes and the 4.743 score.
On an RTX 5090, minor floating-point differences yield 4.721 (\cref{tab:supp-gpu-repro}).
This $-0.022$ difference lies within its 0.025 standard error, with 907 chains matching exactly in completed subtasks.

\begin{table}[!tb]
\centering
\caption{\textbf{Reproducibility across GPUs.} The selected \mwmsplus checkpoint (seed 31337, optimizer step 16,000) on the same 1,000 chains, seeds, and execution horizon.}
\label{tab:supp-gpu-repro}
\small
\setlength{\tabcolsep}{3.5pt}
\begin{tabular}{@{}lcccccc@{}}
\toprule
GPU & \multicolumn{5}{c}{Success (\%) after task} & \\
\cmidrule(lr){2-6}
(RTX) & 1 & 2 & 3 & 4 & 5 & Avg.\ len. \\
\midrule
A5000 & 99.8 & 98.1 & 95.7 & 92.2 & 88.5 & 4.743 \\
5090 & 99.5 & 97.7 & 95.1 & 91.9 & 87.9 & 4.721 \\
\bottomrule
\end{tabular}
\end{table}

\noindent\textbf{Baselines.}
Baselines marked $\ddagger$ in \cref{tab:exp-calvin} report our local evaluations of released checkpoints; the others report published scores.
Four local evaluations use the exact same 1,000 chains, seeds, and initial states as ours.
GeomVLA uses its authors' evaluator, which matches the chains and initial states under its own seeding.
Each baseline keeps its released checkpoint and execution schedule (\cref{tab:supp-baseline-reeval}).
Light-gray rows in \cref{tab:exp-calvin} use extra robot or human-video data beyond CALVIN ABC, or RGB-D observations.
General pretrained models like CLIP, Qwen, or Wan count as standard initialization.

\begin{table}[!tb]
\centering
\caption{\textbf{Published scores and local checkpoint reevaluations.}
Each reevaluation uses 1,000 CALVIN ABC$\rightarrow$D chains.
Reported averages come from the papers; reevaluated rates and averages come from our local tests of the released checkpoints and are used in the main table.
$^{\ast}$GeomVLA uses its authors' evaluation code and seeding on the same 1,000 chains.
}
\label{tab:supp-baseline-reeval}
\begingroup
\fontsize{7.5}{9}\selectfont
\setlength{\tabcolsep}{2pt}
\resizebox{\linewidth}{!}{%
\begin{tabular}{@{}lccccccr@{}}
\toprule
Method & Reported & \multicolumn{5}{c}{Reevaluated success rate (\%)} & Reeval. \\
& avg. len. & 1 & 2 & 3 & 4 & 5 & avg. len. \\
\midrule
VLA-Adapter-Pro & 4.50 & 98.9 & 94.3 & 88.5 & 82.6 & 75.7 & 4.400 \\
FLOWER (pretrained) & 4.53 & 99.4 & 96.7 & 92.2 & 86.9 & 79.6 & 4.548 \\
AVA-VLA & 4.65 & 99.9 & 97.5 & 94.1 & 89.8 & 83.2 & 4.645 \\
Xiaomi-Robotics-0 & 4.75 & 100.0 & 98.6 & 96.0 & 92.3 & 88.1 & 4.750 \\
GeomVLA$^{\ast}$ & 4.62 & 99.9 & 96.8 & 92.4 & 87.1 & 81.3 & 4.575 \\
\bottomrule
\end{tabular}}
\endgroup

\end{table}

\subsection{Additional design studies for \mwmsplus}
\label{sec:supp-plus-ablations}

We study the choices behind \mwmsplus: stage-2 adaptation, state encoding, regularization, additional objectives and inputs, and latent-frame selection.
We first describe the feature projection, because it defines the reference for several studies.

\noindent\textbf{Feature projection.}
\mwms project 3,072D DiT features to the 768D \expert width using a two-layer GELU MLP.
\mwms (Linear) use a single linear layer instead and are otherwise the same.
\Cref{tab:supp-projection} compares the two with a frozen and a continued stage-1 adapter, that is, the stage-1 LoRA parameters $\phi$.
The MLP is slightly better in three of the four comparisons, so it is our default.

\noindent\textbf{Reference policies.}
The adaptation, regularization, and auxiliary-objective studies use \mwms (Linear) with a continued stage-1 adapter (\cref{tab:exp-adaptation}, row~\ref{row:ad-ref}) as their reference.
Latent-frame selection and frame-causal attention use the MLP projection and are compared with \mwms.
Every variant trains across three seeds for 20,000 steps, reporting means $\pm$ sample standard deviations for min~val. and last.
Most variants change one setting; the regularization study also combines settings.

\begin{table}[t]
\centering
\caption{\textbf{Linear and MLP feature projections.}
\mwms (Linear) project block-29 DiT features to the \expert width with one linear layer; \mwms use a two-layer MLP.
Frozen trains only the \expert; continued also trains the rank-32 stage-1 adapter.}
\label{tab:supp-projection}
\footnotesize
\setlength{\tabcolsep}{3pt}
\resizebox{\linewidth}{!}{%
\begin{tabular}{@{}lcccc@{}}
\toprule
& \multicolumn{2}{c}{\mwms (Linear)} & \multicolumn{2}{c}{\mwms} \\
\cmidrule(lr){2-3}\cmidrule(l){4-5}
Stage-1 adapter in stage~2 & min~val. & last & min~val. & last \\
\midrule
Frozen & \result{3.510}{0.114} & \result{3.462}{0.054} & \result{3.517}{0.106} & \result{3.513}{0.077} \\
Continued & \result{4.432}{0.046} & \result{4.543}{0.059} & \result{4.528}{0.113} & \result{4.512}{0.067} \\
\bottomrule
\end{tabular}}

\end{table}

\noindent\textbf{Stage-2 adaptation.}
\Cref{tab:exp-adaptation} asks how the stage-1 adapter should be used during stage~2.
\emph{Frozen stage-1 adapter} keeps the adapter fixed and trains only the \expert.
\emph{Fresh rank 32 on pretrained Wan} skips stage~1 and trains a new adapter on the original Wan weights through the action loss alone.
\emph{Stage-1 adapter + fresh rank 16} keeps the stage-1 adapter fixed and trains a second, rank-16 adapter on top of it.
\emph{Continue stage-1 rank 32} (row~\ref{row:ad-ref}) trains the stage-1 adapter itself and is the reference.
Rows~\ref{row:ad-r64}--\ref{row:ad-shift} each change this reference once.
\emph{Expand and continue rank 64} appends 32 zero-initialized ranks to the stage-1 adapter and trains all 64 ranks.
\emph{Fourier state features} encode the 15D robot state with four Fourier bands before linear projection.
\emph{Shifts and consistency} add random image shifts and the consistency loss described below.
Continuing the stage-1 adapter outperforms both freezing it and skipping stage~1, which supports both training stages within these experiments.

\begin{table}[t]
\centering
\caption{\textbf{Policy-adaptation ablations with \mwms (Linear).}
Rows~\ref{row:ad-r64}--\ref{row:ad-shift} each change the reference row~\ref{row:ad-ref} once, independently of one another.
Dark and light blue mark the best and second-best mean in each column.}
\label{tab:exp-adaptation}
\footnotesize
\setlength{\tabcolsep}{2.5pt}
\setcounter{adaptrow}{0}
\begin{tabular}{@{}clcc@{}}
\toprule
\# & Adapter or training variant & min~val. & last \\
\midrule
\multicolumn{4}{@{}l}{\textit{(a) Use of the stage-1 adapter}} \\
\adaptrowlabel{row:ad-frozen} & Frozen stage-1 adapter & \result{3.510}{0.114} & \result{3.462}{0.054} \\
\adaptrowlabel{row:ad-fresh} & Fresh rank 32 on pretrained Wan & \result{3.435}{0.455} & \result{3.646}{0.270} \\
\adaptrowlabel{row:ad-r16} & Stage-1 adapter + fresh rank 16 & \result{4.188}{0.132} & \result{4.262}{0.043} \\
\adaptrowlabel{row:ad-ref} & Continue stage-1 rank 32 (reference) & \result{4.432}{0.046} & \result{4.543}{0.059} \\
\adaptrowlabel{row:ad-r64} & Expand and continue rank 64 & \ranksecond \result{4.456}{0.071} & \result{4.586}{0.068} \\
\midrule
\multicolumn{4}{@{}l}{\textit{(b) Additions to row~\ref{row:ad-ref}}} \\
\adaptrowlabel{row:ad-fourier} & Row~\ref{row:ad-ref} + Fourier state features & \result{4.386}{0.149} & \ranksecond \result{4.610}{0.033} \\
\adaptrowlabel{row:ad-shift} & Row~\ref{row:ad-ref} + shifts and consistency & \rankfirst \result{4.577}{0.024} & \rankfirst \result{4.643}{0.041} \\
\bottomrule
\end{tabular}

\end{table}

\noindent\textbf{Regularization.}
\Cref{tab:supp-regularization} varies three settings.
\emph{Shift} applies random pad-and-crop offsets, listed as static-camera pixel radius (gripper uses half).
\emph{Consistency weight} $\lambda$ scales a symmetric KL loss between two independently shifted views of the same observation.
\emph{Future-latent noise} is either fixed during training or resampled every step; validation and inference always use the fixed sample.
Small shifts with unit-weight consistency give the best results, which motivated the regularization in \mwmsplus.

\begin{table}[t]
\centering
\caption{\textbf{Regularization studies underlying \mwmsplus.}
The first row is the \mwms (Linear) reference, \cref{tab:exp-adaptation}, row~\ref{row:ad-ref}; the other rows change one or more of the listed settings.
Shift is the static-camera padding radius in native pixels before resizing; the gripper radius is half as large.
Nonzero consistency weights use two independently shifted observations and symmetric KL between action distributions.
Resampled noise is redrawn in future latent slots at every optimizer step, while Constant noise reuses one sample; validation and inference always use the constant sample.
Dark and light blue mark the best and second-best mean in each column.}
\label{tab:supp-regularization}
\footnotesize
\setlength{\tabcolsep}{3pt}
\resizebox{\linewidth}{!}{%
\begin{tabular}{@{}ccccc@{}}
\toprule
Shift (px) & Consist. $\lambda$ & Latent noise & min~val. & last \\
\midrule
0 & 0 & Constant & \result{4.432}{0.046} & \result{4.543}{0.059} \\
8 & 0 & Constant & \result{4.377}{0.162} & \result{4.582}{0.028} \\
4 & 1 & Constant & \rankfirst \result{4.577}{0.024} & \rankfirst \result{4.643}{0.041} \\
8 & 1 & Constant & \ranksecond \result{4.483}{0.238} & \result{4.577}{0.138} \\
16 & 1 & Constant & \result{4.215}{0.279} & \result{4.426}{0.067} \\
8 & 3 & Constant & \result{4.456}{0.106} & \result{4.534}{0.105} \\
0 & 0 & Resampled & \result{4.339}{0.381} & \result{4.475}{0.097} \\
8 & 1 & Resampled & \result{4.424}{0.078} & \ranksecond \result{4.621}{0.021} \\
\bottomrule
\end{tabular}}

\end{table}

\begin{figure*}[t]
\centering
\includegraphics[width=\textwidth]{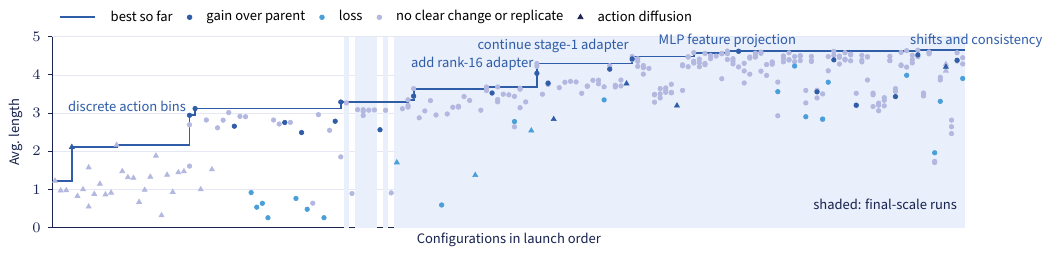}
\caption{\textbf{Agent-assisted search trajectory on CALVIN.}
Each marker is one scored run, placed in the column of its configuration; seed replicates share a column.
Marker color compares a run with its parent under the threshold of \cref{sec:supp-agent-search}.
Triangles use action diffusion; runs scored with an earlier evaluator are omitted.
The line tracks the best average sequence length so far, with labels at the main design changes.}
\label{fig:supp-search-trajectory}
\end{figure*}

\begin{table}[t]
\centering
\caption{\textbf{Additional policy-design studies.}
The reference in (a) is \cref{tab:exp-adaptation}, row~\ref{row:ad-ref}; the reference in (b) is \mwms with a continued stage-1 adapter (\cref{tab:supp-projection}).
Each variant changes its panel's reference independently.
Smoothing uses a one-bin Gaussian width; the state task predicts sixteen future proprioceptive states; history adds two observations spaced twelve steps apart, optionally with twelve past actions.
The video loss has unit weight.
The causal mask restricts attention by latent-frame and action time; its runs use the MLP projection of \mwms and are compared separately.
Dark and light blue mark the best and second-best mean in each column within each panel.}
\label{tab:supp-policy-designs}
\footnotesize
\setlength{\tabcolsep}{3pt}
\begin{tabular}{@{}lcc@{}}
\toprule
\multicolumn{3}{@{}l}{\textbf{(a) \mwms (Linear)}} \\
Variant & min~val. & last \\
\midrule
Reference & \ranksecond \result{4.432}{0.046} & \rankfirst \result{4.543}{0.059} \\
Action-bin smoothing & \result{4.418}{0.145} & \result{4.442}{0.123} \\
Future-state auxiliary task & \result{4.358}{0.068} & \result{4.410}{0.163} \\
Two past observations & \result{4.420}{0.280} & \result{4.455}{0.108} \\
Past observations and actions & \result{4.065}{0.259} & \result{4.355}{0.084} \\
Task-balanced sampling & \result{4.309}{0.251} & \ranksecond \result{4.509}{0.126} \\
Video-denoising auxiliary loss & \rankfirst \result{4.475}{0.045} & \result{4.484}{0.021} \\
\midrule
\multicolumn{3}{@{}l}{\textbf{(b) \mwms}} \\
Reference & \rankfirst \result{4.528}{0.113} & \rankfirst \result{4.512}{0.067} \\
Frame-causal attention & \result{4.484}{0.078} & \result{4.508}{0.009} \\
\bottomrule
\end{tabular}

\end{table}

\begin{table}[tb]
\centering
\caption{\textbf{Latent-frame selection for the \expert.}
We retain a prefix of the five DiT latent frames; frame 0 is the conditioning-frame latent.
All variants use the MLP projection, predict 17 actions, and execute twelve.
Selection occurs after DiT feature extraction, so the backbone computation stays the same.
Dark and light blue mark the best and second-best mean in each column.}
\label{tab:supp-latent-frames}
\footnotesize
\setlength{\tabcolsep}{4pt}
\begin{tabular}{@{}lcc@{}}
\toprule
Retained latent frames & min~val. & last \\
\midrule
5 (all) & \rankfirst \result{4.528}{0.113} & \ranksecond \result{4.512}{0.067} \\
4 (frames 0--3) & \result{4.462}{0.105} & \result{4.435}{0.026} \\
3 (frames 0--2) & \result{4.413}{0.112} & \result{4.451}{0.018} \\
2 (frames 0--1) & \ranksecond \result{4.508}{0.112} & \rankfirst \result{4.526}{0.065} \\
1 (frame 0 only) & \result{4.132}{0.336} & \result{4.506}{0.080} \\
\bottomrule
\end{tabular}

\end{table}

\noindent\textbf{Additional objectives and inputs.}
\Cref{tab:supp-policy-designs} tests changes to the training objective, the inputs, and the attention pattern.
\emph{Action-bin smoothing} replaces each one-hot bin target with a Gaussian over neighboring bins, one bin wide.
\emph{Future-state auxiliary task} adds a loss that predicts the robot states of the next sixteen steps, one from each action query.
\emph{Two past observations} append VAE latents from the previous two replanning steps (12 steps apart).
\emph{Past observations and actions} also add the last 12 executed actions as tokens.
\emph{Task-balanced sampling} weights training windows so that each of the 34 tasks is sampled equally often.
\emph{Video-denoising auxiliary loss} retains the stage-1 video loss (unit weight) during stage~2.
\emph{Frame-causal attention} restricts each token to attend only to the same or earlier times.
Against every change, the reference stays best in at least one checkpoint column, so \mwmsplus keep the action loss alone, the current observation, and full attention.

\noindent\textbf{Latent-frame selection.}
The DiT outputs five latent frames: one observed frame and four future frames.
\Cref{tab:supp-latent-frames} feeds only the first $k\in\{1,\dots,5\}$ frames to the \expert while keeping all five inside the DiT.
Keeping all five frames ($k=5$) gives the best min~val. score and a near-best last score, so we use all five.

\subsection{Agent-assisted search over \expert designs}
\label{sec:supp-agent-search}

The design choices in \cref{sec:supp-plus-ablations} emerged from a semi-autonomous search on CALVIN using Claude Code under author supervision.
Authors set search directions, while the agent proposed configurations and queued training runs.

\noindent\textbf{Search stages.}
Runs moved through three training budgets.
Screening runs trained for 2,000 steps on 7\% of the data to filter ideas.
Intermediate runs tested promising settings at larger budgets.
Final-scale runs trained for 20,000 steps on all data with EMA, and every retained choice rests on them.
Finished runs were re-scored with the 1,000-chain protocol of \cref{sec:supp-protocols}.

\begin{figure*}[t]
\centering
\includegraphics[width=0.74\linewidth]{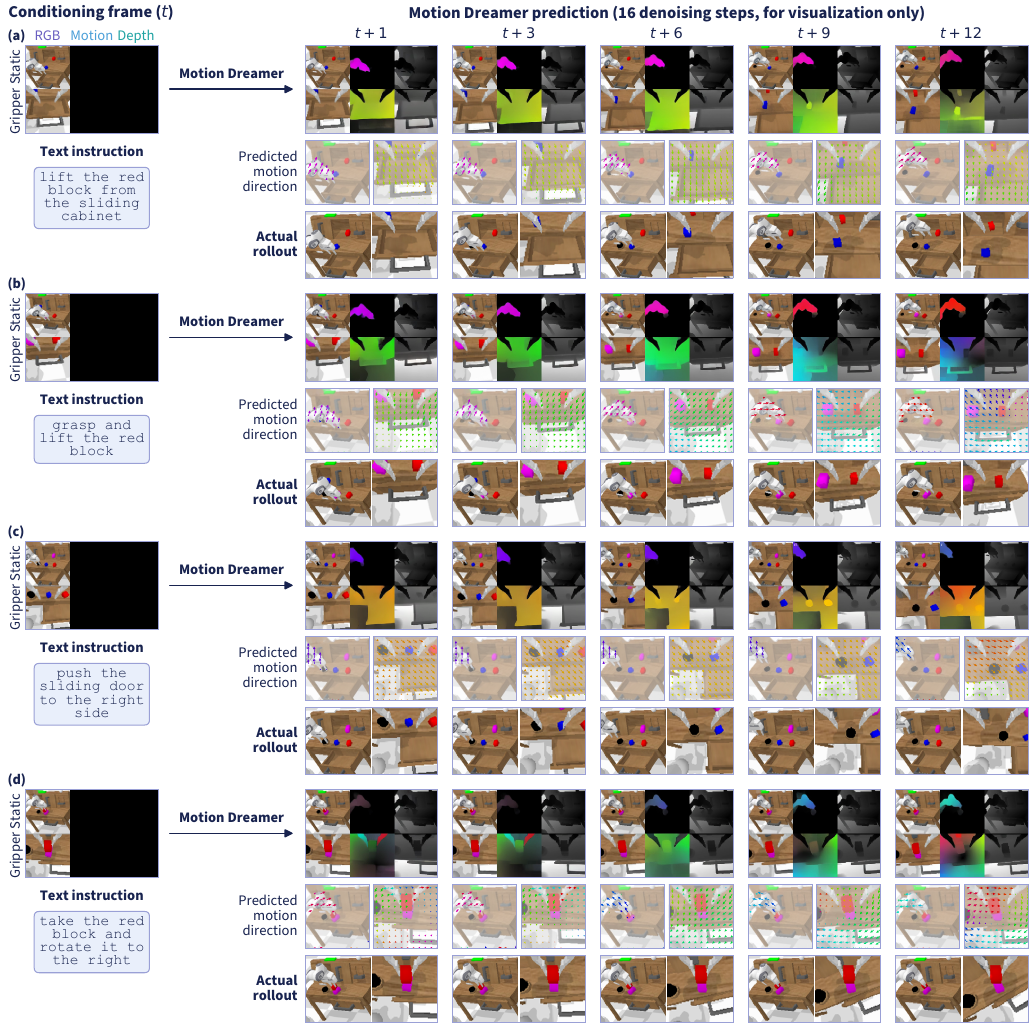}
\caption{\textbf{\dreamer predictions during CALVIN rollouts.}
Each sample is one replanning point of an evaluation chain, with its language instruction.
Left: the conditioning frame at time $t$, whose motion and depth tiles are black.
Top right (Motion Dreamer): five of the 16 predicted tiled frames, decoded after sixteen denoising steps for visualization only; the policy uses single-pass DiT features.
Middle right (Predicted motion direction): sparse arrows on the faded predicted static (left) and gripper (right) RGB tiles show directions recovered from the hue of the decoded motion tiles, with arrow lengths normalized per tile, as in \cref{fig:exp-dreamer-rollout}.
Bottom right (Actual rollout): the static and gripper RGB images observed in the simulator after the same number of executed actions.
The policy executes twelve actions of each plan before it replans, so the columns stop at $t+12$.
The samples come from three evaluation chains; (b) and (d) come from the same chain.}
\label{fig:supp-dreamer-rollouts}
\end{figure*}

\noindent\textbf{Tracking the trajectory.}
We rebuild the trajectory automatically from saved configuration and evaluation logs.
Each run links to the closest earlier configuration as its parent (identical configurations are seed replicates).
A change counts as a gain or loss if it exceeds $2\sqrt{s_a^2 + s_b^2 + \sigma^2}$.
Here $s_a$ and $s_b$ are the chain-level standard errors, and $\sigma$ is the stage seed spread (0.43 for screening, 0.15 for final scale).

\noindent\textbf{Resulting design choices.}
\Cref{fig:supp-search-trajectory} shows the full trajectory.
Along the best-so-far path, the search switched from action diffusion to discrete bins, continued the stage-1 adapter, and added the MLP projection plus shift consistency.
We then manually combined these gains into \mwmsplus.
All reported results follow the standard protocol in \cref{sec:supp-protocols}.

\subsection{Qualitative closed-loop rollouts}
\label{sec:supp-calvin-rollouts}

The validation windows in \cref{sec:supp-prediction} come from demonstrations, while closed-loop rollouts reach the states that the policy produces.
\Cref{fig:supp-dreamer-rollouts} decodes predictions at evaluation replanning points with clear gripper motion, including reaching, sliding a door, and rotating a block.
We denoise future latents for sixteen steps from the same noise used for policy features.
We decode the stage-1 \dreamer, since stage~2 optimizes features for control rather than video decoding.
The predicted motion tiles track the arm and the gripper-view motion, and the depth tiles stay aligned with the predicted RGB.
Predictions are compared up to $t+12$, the last frame that follows actions of the same plan.

\twocolumn[{%
\begin{minipage}{\textwidth}
\centering
\captionsetup{type=table,skip=4pt}%
\caption{\textbf{RGB DreamSim versus future frame index.}
Values are DreamSim $\times 100$ at sixteen denoising steps; lower is better.
Frames 1--16 are scored; frame 0 is the conditioning frame.
M and D denote motion and depth targets.}
\label{tab:supp-dreamsim-frames}
\footnotesize
\renewcommand{\arraystretch}{0.92}
\setlength{\tabcolsep}{3.2pt}
\begin{tabular}{@{}l*{16}{c}@{}}
\toprule
& \multicolumn{16}{c}{Future frame index} \\
\cmidrule(l){2-17}
Prediction & 1 & 2 & 3 & 4 & 5 & 6 & 7 & 8 & 9 & 10 & 11 & 12 & 13 & 14 & 15 & 16 \\
\midrule
\multicolumn{17}{@{}l}{\emph{CALVIN}} \\
RGB & \textbf{3.9} & \textbf{5.0} & 6.2 & 7.1 & 7.6 & 8.3 & 8.9 & 9.4 & 9.6 & 9.9 & 10.1 & 10.4 & 10.6 & 10.9 & 11.2 & 11.5 \\
RGB+M & 4.7 & 5.7 & 6.3 & 6.9 & 7.3 & 7.5 & 7.8 & 8.0 & 8.4 & 8.5 & 8.7 & 8.9 & 9.0 & 9.1 & 9.2 & \textbf{9.3} \\
RGB+M+D & 4.2 & 5.2 & \textbf{5.9} & \textbf{6.4} & \textbf{6.7} & \textbf{7.1} & \textbf{7.5} & \textbf{7.7} & \textbf{8.1} & \textbf{8.3} & \textbf{8.4} & \textbf{8.6} & \textbf{8.8} & \textbf{9.0} & \textbf{9.1} & \textbf{9.3} \\
\midrule
\multicolumn{17}{@{}l}{\emph{DROID}} \\
RGB & \textbf{5.2} & 7.1 & 9.2 & 10.7 & 12.4 & 14.1 & 15.6 & 16.5 & 17.2 & 18.0 & 18.7 & 19.2 & 19.4 & 19.7 & 20.0 & 20.2 \\
RGB+M+D & 5.4 & \textbf{6.4} & \textbf{7.8} & \textbf{8.9} & \textbf{10.1} & \textbf{11.3} & \textbf{12.0} & \textbf{12.8} & \textbf{13.8} & \textbf{14.2} & \textbf{14.6} & \textbf{15.0} & \textbf{15.6} & \textbf{15.9} & \textbf{16.2} & \textbf{16.4} \\
\bottomrule
\end{tabular}
\end{minipage}

\vspace{6pt}

\begin{minipage}{\textwidth}
\centering
\includegraphics[width=0.90\linewidth]{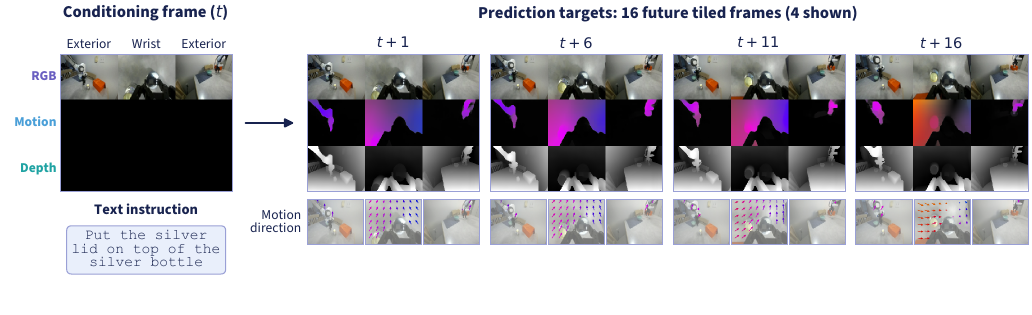}
\captionsetup{type=figure,skip=4pt}%
\caption{\textbf{View tiling on DROID.}
Each tiled frame is a $3\times3$ image grid with RGB, dense pixel motion, and relative depth as rows and the two exterior cameras and the wrist camera as columns.
Left: the condition is the observed tiled frame, whose motion and depth tiles are black, together with the language instruction.
Right: four of the 16 future tiled frames that the video model learns to predict, at offsets $t+1$, $t+6$, $t+11$, and $t+16$.
Below each frame, sparse arrows on the faded RGB tiles of the three cameras show the direction of the dense pixel motion that the motion tiles encode as hue; arrow lengths are normalized per tile.
The example shows ground-truth targets from a DROID training episode, computed with RAFT-large and Video Depth Anything.}
\label{fig:supp-view-tiling-droid}
\end{minipage}

\vspace{8pt}
}]

\begingroup
\setlength{\textfloatsep}{8pt plus 2pt minus 2pt}
\section{Prediction quality and protocol}
\label{sec:supp-prediction}

This section describes how we evaluate \dreamer predictions and reports the values behind \cref{fig:exp-video-rgb}.

\noindent\textbf{Protocol.}
Each model predicts a 17-frame clip from the conditioning frame and the language instruction on held-out validation windows.
CALVIN uses static and gripper views from ABC validation, while DROID uses two exterior views and one wrist view from a held-out split.
We score frames 1--16 and average over all windows and views.
RGB quality uses DreamSim~\cite{fu2023dreamsim}, where lower is better.
Motion and depth use PSNR on normalized maps, measuring image appearance rather than absolute displacement or metric depth.
DROID view tiling uses three cameras, giving a $3\times3$ image grid (\cref{fig:supp-view-tiling-droid}).

\noindent\textbf{RGB quality versus denoising steps.}
\Cref{tab:supp-dreamsim-steps} lists the values plotted in \cref{fig:exp-video-rgb}.
The full model gives the lowest DreamSim at every denoising budget on both datasets.
Quality saturates at eight to sixteen steps, and sixteen steps improve on thirty-two for all variants.

\begin{table}[t]
\centering
\captionsetup{skip=4pt}
\caption{\textbf{RGB DreamSim versus denoising steps.}
Numerical values of \cref{fig:exp-video-rgb}; lower is better.
M and D denote motion and depth targets.}
\label{tab:supp-dreamsim-steps}
\footnotesize
\renewcommand{\arraystretch}{0.92}
\setlength{\tabcolsep}{4pt}
\begin{tabular}{@{}lcccccc@{}}
\toprule
& \multicolumn{6}{c}{Denoising steps} \\
\cmidrule(l){2-7}
Prediction & 1 & 2 & 4 & 8 & 16 & 32 \\
\midrule
\multicolumn{7}{@{}l}{\emph{CALVIN}} \\
RGB & 0.204 & 0.128 & 0.095 & 0.090 & 0.088 & 0.093 \\
RGB+M & 0.181 & 0.100 & 0.081 & 0.078 & 0.078 & 0.081 \\
RGB+M+D & \textbf{0.168} & \textbf{0.090} & \textbf{0.076} & \textbf{0.075} & \textbf{0.075} & \textbf{0.077} \\
\midrule
\multicolumn{7}{@{}l}{\emph{DROID}} \\
RGB & 0.271 & 0.201 & 0.177 & 0.166 & 0.152 & 0.155 \\
RGB+M+D & \textbf{0.200} & \textbf{0.153} & \textbf{0.130} & \textbf{0.121} & \textbf{0.123} & \textbf{0.126} \\
\bottomrule
\end{tabular}
\end{table}

\noindent\textbf{RGB quality versus frame index.}
\Cref{tab:supp-dreamsim-frames} breaks the sixteen-step results down by future frame.
Errors grow with the horizon for all variants, but more slowly with motion and depth targets, so these targets mainly help long-horizon prediction.
The full model leads from frame~3 on CALVIN and frame~2 on DROID, reaching a 2.2-point gap on CALVIN and a 3.8-point gap on DROID at frame~16.

\noindent\textbf{Motion and depth targets.}
For \cref{tab:exp-video-targets}, the extraction baseline applies RAFT~\cite{teed2020raft} and Video Depth Anything~\cite{chen2025video} to RGB-only predictions.
Motion targets encode optical flow between frames eight steps apart, so motion is scored on frames 1--8 and depth on frames 1--16.
\endgroup

\clearpage
\onecolumn
\begingroup
\raggedbottom
\section{Raw CALVIN results}
\label{sec:supp-raw-calvin}

\noindent\begin{minipage}[t]{0.55\textwidth}
\vspace{0pt}
This section lists the numerical values behind our CALVIN plots and per-seed ablations.
Every entry is an average sequence length over 1,000 chains.
\Cref{tab:supp-horizon} gives the execution-horizon sweep of two fixed checkpoints.

\noindent\textbf{Three-seed ablations.}
\Cref{tab:supp-raw-modalities,tab:supp-raw-adaptation,tab:supp-raw-regularization,tab:supp-raw-designs} give the scores of seeds 242, 777, and 31337 for the modality and policy-design ablations.
Per seed, min~val. uses the lowest-validation-MSE checkpoint (\texttt{best.pt}), and last uses the final checkpoint (\texttt{last.pt}).
The aggregate columns give the mean and sample standard deviation over these seeds.
\Cref{tab:supp-raw-plus} gives the \mwmsplus scores for the same seeds.
Reference configurations keep the same scores across studies, and linear and MLP projections are kept distinct.

\end{minipage}\hfill
\begin{minipage}[t]{0.42\textwidth}
\vspace{0pt}
\begingroup
\centering
\captionsetup{type=table,hypcap=false}
\caption{\textbf{Execution-horizon sweep values.}
CALVIN average sequence length over 1,000 chains for the two fixed checkpoints in \cref{fig:exp-horizon}.
}
\label{tab:supp-horizon}
\footnotesize
\setlength{\tabcolsep}{6pt}
\begin{tabular}{@{}ccc@{}}
\toprule
Executed actions & \mwmsplus & \mwms (Linear) \\
\midrule
6 & 4.429 & -- \\
7 & 4.543 & -- \\
8 & 4.657 & -- \\
9 & 4.670 & 4.508 \\
10 & 4.699 & 4.515 \\
11 & 4.698 & 4.499 \\
12 & \textbf{4.743} & \textbf{4.598} \\
13 & 4.688 & 4.572 \\
14 & 4.699 & 4.543 \\
15 & 4.737 & 4.572 \\
16 & 4.703 & 4.535 \\
17 & 4.680 & 4.514 \\
\bottomrule
\end{tabular}

\endgroup

\end{minipage}
\par
\par\medskip
\noindent\begin{minipage}{\linewidth}
\captionsetup{type=table,hypcap=false}
\centering
\caption{\textbf{Raw predictive-feature and modality results.}
Per-seed average sequence lengths for the base-recipe configurations reported in \cref{tab:exp-modalities}.
Head only freezes the backbone LoRA; head + LoRA continues its adaptation.
Both checkpoint rules use the same three training seeds.}
\label{tab:supp-raw-modalities}
\footnotesize
\setlength{\tabcolsep}{4pt}
\begin{tabular}{@{}lrrrrrrrr@{}}
\toprule
& \multicolumn{3}{c}{min~val. (seed)} & \multicolumn{3}{c}{last (seed)} & \multicolumn{2}{c}{Mean $\pm$ std.} \\
\cmidrule(lr){2-4}\cmidrule(lr){5-7}\cmidrule(l){8-9}
Configuration & 242 & 777 & 31337 & 242 & 777 & 31337 & min~val. & last \\
\midrule
DINOv3-B/16 only, head only & 2.463 & 2.643 & 2.816 & 2.409 & 2.757 & 2.562 & \result{2.641}{0.177} & \result{2.576}{0.174} \\
Vanilla Wan $1\times2$, head only & 1.961 & 1.705 & 1.736 & 1.925 & 1.725 & 1.754 & \result{1.801}{0.140} & \result{1.801}{0.108} \\
Vanilla Wan $1\times2$, head + LoRA & 3.432 & 3.641 & 3.568 & 3.530 & 3.778 & 3.916 & \result{3.547}{0.106} & \result{3.741}{0.196} \\
World model, head only & 2.845 & 2.833 & 3.502 & 3.491 & 3.472 & 3.433 & \result{3.060}{0.383} & \result{3.465}{0.030} \\
World model, head + LoRA & 4.232 & 4.480 & 4.346 & 4.327 & 4.452 & 4.375 & \result{4.353}{0.124} & \result{4.385}{0.063} \\
World model + padded features, head + LoRA & 4.352 & 4.375 & 4.483 & 4.210 & 4.380 & 4.472 & \result{4.403}{0.070} & \result{4.354}{0.133} \\
Motion-only (DAWN-style), head only & 3.438 & 3.386 & 3.408 & 3.435 & 3.416 & 3.441 & \result{3.411}{0.026} & \result{3.431}{0.013} \\
Motion-only (DAWN-style), head + LoRA & 4.133 & 4.263 & 3.834 & 4.124 & 4.169 & 4.063 & \result{4.077}{0.220} & \result{4.119}{0.053} \\
\mwms (RGB + depth), head only & 3.336 & 3.190 & 3.405 & 3.365 & 3.375 & 3.427 & \result{3.310}{0.110} & \result{3.389}{0.033} \\
\mwms (RGB + depth), head + LoRA & 4.379 & 4.488 & 4.374 & 4.355 & 4.521 & 4.496 & \result{4.414}{0.064} & \result{4.457}{0.090} \\
\mwms (RGB + motion), head only & 3.173 & 3.478 & 3.523 & 3.498 & 3.321 & 3.637 & \result{3.391}{0.190} & \result{3.485}{0.158} \\
\mwms (RGB + motion), head + LoRA & 4.470 & 3.866 & 4.476 & 4.470 & 4.537 & 4.507 & \result{4.271}{0.350} & \result{4.505}{0.034} \\
\begin{tabular}[c]{@{}l@{}}Dual branch (RynnWorld-4D-style),\\head only\end{tabular} & 3.134 & 3.308 & 3.408 & 3.484 & 3.353 & 3.411 & \result{3.283}{0.139} & \result{3.416}{0.066} \\
\begin{tabular}[c]{@{}l@{}}Dual branch (RynnWorld-4D-style),\\head + LoRA\end{tabular} & 3.665 & 3.711 & 3.850 & 3.671 & 3.892 & 3.788 & \result{3.742}{0.096} & \result{3.784}{0.111} \\
\mwms (RGB + motion + depth), head only & 3.557 & 3.397 & 3.597 & 3.581 & 3.429 & 3.528 & \result{3.517}{0.106} & \result{3.513}{0.077} \\
\mwms (RGB + motion + depth), head + LoRA & 4.625 & 4.555 & 4.403 & 4.526 & 4.439 & 4.570 & \result{4.528}{0.113} & \result{4.512}{0.067} \\
\mwms + DINOv3-B/16, head only & 3.526 & 3.466 & 3.450 & 3.551 & 3.464 & 3.288 & \result{3.481}{0.040} & \result{3.434}{0.134} \\
\mwms + DINOv3-B/16, head + LoRA & 4.384 & 4.581 & 4.362 & 4.439 & 4.548 & 4.485 & \result{4.442}{0.121} & \result{4.491}{0.055} \\
\bottomrule
\end{tabular}

\end{minipage}
\par\bigskip
\noindent\begin{minipage}{\linewidth}
\captionsetup{type=table,hypcap=false}
\centering
\caption{\textbf{Raw \mwmsplus results.}
Per-seed average sequence lengths at three checkpoints of the same training runs.
\Cref{tab:exp-calvin} reports seed 31337 at step 16,000.}
\label{tab:supp-raw-plus}
\footnotesize
\setlength{\tabcolsep}{4pt}
\begin{tabular}{@{}lrrrr@{}}
\toprule
Checkpoint & 242 & 777 & 31337 & Mean $\pm$ std. \\
\midrule
Step 16,000 & 4.628 & 4.706 & 4.743 & \result{4.692}{0.059} \\
last (step 20,000) & 4.629 & 4.636 & 4.708 & \result{4.658}{0.044} \\
min~val. & 4.584 & 4.068 & 4.631 & \result{4.428}{0.312} \\
\bottomrule
\end{tabular}

\end{minipage}
\par
\clearpage
\par\medskip
\noindent\begin{minipage}{\linewidth}
\captionsetup{type=table,hypcap=false}
\centering
\caption{\textbf{Raw action-decoder and adaptation results.}
These rows also cover both linear-projection settings in \cref{tab:supp-projection}; its MLP settings appear in \cref{tab:supp-raw-modalities} as full \mwms with head only and head + LoRA.}
\label{tab:supp-raw-adaptation}
\footnotesize
\setlength{\tabcolsep}{4pt}
\begin{tabular}{@{}lrrrrrrrr@{}}
\toprule
& \multicolumn{3}{c}{min~val. (seed)} & \multicolumn{3}{c}{last (seed)} & \multicolumn{2}{c}{Mean $\pm$ std.} \\
\cmidrule(lr){2-4}\cmidrule(lr){5-7}\cmidrule(l){8-9}
Configuration & 242 & 777 & 31337 & 242 & 777 & 31337 & min~val. & last \\
\midrule
\multicolumn{9}{@{}l}{\textit{Action decoders (\cref{tab:exp-heads}); MLP projection}} \\
L1 regression & 3.939 & 3.308 & 3.868 & 3.939 & 4.167 & 3.868 & \result{3.705}{0.346} & \result{3.991}{0.156} \\
Action diffusion & 4.281 & 4.209 & 4.108 & 4.267 & 4.209 & 4.127 & \result{4.199}{0.087} & \result{4.201}{0.070} \\
Discrete classification & 4.625 & 4.555 & 4.403 & 4.526 & 4.439 & 4.570 & \result{4.528}{0.113} & \result{4.512}{0.067} \\
\midrule
\multicolumn{9}{@{}l}{\textit{Stage-2 adaptation (\cref{tab:exp-adaptation}); linear projection}} \\
Frozen stage-1 adapter & 3.445 & 3.642 & 3.443 & 3.477 & 3.507 & 3.402 & \result{3.510}{0.114} & \result{3.462}{0.054} \\
Fresh rank 32 on pretrained Wan & 3.562 & 2.930 & 3.812 & 3.637 & 3.381 & 3.921 & \result{3.435}{0.455} & \result{3.646}{0.270} \\
Stage-1 adapter + fresh rank 16 & 4.041 & 4.298 & 4.225 & 4.254 & 4.308 & 4.224 & \result{4.188}{0.132} & \result{4.262}{0.043} \\
Continue stage-1 rank 32 & 4.419 & 4.394 & 4.483 & 4.481 & 4.549 & 4.598 & \result{4.432}{0.046} & \result{4.543}{0.059} \\
Expand and continue rank 64 & 4.374 & 4.506 & 4.487 & 4.618 & 4.507 & 4.632 & \result{4.456}{0.071} & \result{4.586}{0.068} \\
Continue rank 32 + Fourier state features & 4.467 & 4.214 & 4.476 & 4.625 & 4.633 & 4.572 & \result{4.386}{0.149} & \result{4.610}{0.033} \\
Continue rank 32 + shifts and consistency & 4.552 & 4.600 & 4.578 & 4.624 & 4.690 & 4.615 & \result{4.577}{0.024} & \result{4.643}{0.041} \\
\bottomrule
\end{tabular}

\end{minipage}
\par
\par\medskip
\noindent\begin{minipage}{\linewidth}
\captionsetup{type=table,hypcap=false}
\centering
\caption{\textbf{Raw regularization results.}
Configurations list shift radius (pixels), consistency weight $\lambda$, and future-latent noise, in that order, following \cref{tab:supp-regularization}.
All rows use the linear feature projection.}
\label{tab:supp-raw-regularization}
\footnotesize
\setlength{\tabcolsep}{4pt}
\begin{tabular}{@{}lrrrrrrrr@{}}
\toprule
& \multicolumn{3}{c}{min~val. (seed)} & \multicolumn{3}{c}{last (seed)} & \multicolumn{2}{c}{Mean $\pm$ std.} \\
\cmidrule(lr){2-4}\cmidrule(lr){5-7}\cmidrule(l){8-9}
Configuration & 242 & 777 & 31337 & 242 & 777 & 31337 & min~val. & last \\
\midrule
0 / 0 / Constant & 4.419 & 4.394 & 4.483 & 4.481 & 4.549 & 4.598 & \result{4.432}{0.046} & \result{4.543}{0.059} \\
8 / 0 / Constant & 4.268 & 4.563 & 4.300 & 4.586 & 4.608 & 4.552 & \result{4.377}{0.162} & \result{4.582}{0.028} \\
4 / 1 / Constant & 4.552 & 4.600 & 4.578 & 4.624 & 4.690 & 4.615 & \result{4.577}{0.024} & \result{4.643}{0.041} \\
8 / 1 / Constant & 4.618 & 4.623 & 4.209 & 4.642 & 4.671 & 4.418 & \result{4.483}{0.238} & \result{4.577}{0.138} \\
16 / 1 / Constant & 3.907 & 4.451 & 4.288 & 4.392 & 4.383 & 4.503 & \result{4.215}{0.279} & \result{4.426}{0.067} \\
8 / 3 / Constant & 4.402 & 4.389 & 4.578 & 4.413 & 4.592 & 4.598 & \result{4.456}{0.106} & \result{4.534}{0.105} \\
0 / 0 / Resampled & 4.555 & 4.563 & 3.899 & 4.583 & 4.447 & 4.395 & \result{4.339}{0.381} & \result{4.475}{0.097} \\
8 / 1 / Resampled & 4.433 & 4.342 & 4.498 & 4.645 & 4.606 & 4.612 & \result{4.424}{0.078} & \result{4.621}{0.021} \\
\bottomrule
\end{tabular}

\end{minipage}
\par
\par\medskip
\noindent\begin{minipage}{\linewidth}
\captionsetup{type=table,hypcap=false}
\centering
\caption{\textbf{Raw policy-design and latent-frame results.}
The five-frame row is the MLP reference for frame-causal attention.
Latent-frame selection changes only the features passed to the \expert, after the shared DiT forward pass.}
\label{tab:supp-raw-designs}
\footnotesize
\setlength{\tabcolsep}{4pt}
\begin{tabular}{@{}lrrrrrrrr@{}}
\toprule
& \multicolumn{3}{c}{min~val. (seed)} & \multicolumn{3}{c}{last (seed)} & \multicolumn{2}{c}{Mean $\pm$ std.} \\
\cmidrule(lr){2-4}\cmidrule(lr){5-7}\cmidrule(l){8-9}
Configuration & 242 & 777 & 31337 & 242 & 777 & 31337 & min~val. & last \\
\midrule
\multicolumn{9}{@{}l}{\textit{Additional objectives and inputs (\cref{tab:supp-policy-designs}); linear projection}} \\
Reference & 4.419 & 4.394 & 4.483 & 4.481 & 4.549 & 4.598 & \result{4.432}{0.046} & \result{4.543}{0.059} \\
Action-bin smoothing & 4.583 & 4.311 & 4.361 & 4.541 & 4.480 & 4.305 & \result{4.418}{0.145} & \result{4.442}{0.123} \\
Future-state auxiliary task & 4.288 & 4.424 & 4.361 & 4.293 & 4.596 & 4.342 & \result{4.358}{0.068} & \result{4.410}{0.163} \\
Two past observations & 4.098 & 4.598 & 4.565 & 4.339 & 4.554 & 4.471 & \result{4.420}{0.280} & \result{4.455}{0.108} \\
Past observations and actions & 4.103 & 4.303 & 3.789 & 4.315 & 4.451 & 4.299 & \result{4.065}{0.259} & \result{4.355}{0.084} \\
Task-balanced sampling & 4.468 & 4.440 & 4.020 & 4.653 & 4.458 & 4.416 & \result{4.309}{0.251} & \result{4.509}{0.126} \\
Video-denoising auxiliary loss & 4.509 & 4.424 & 4.493 & 4.461 & 4.500 & 4.492 & \result{4.475}{0.045} & \result{4.484}{0.021} \\
\midrule
\multicolumn{9}{@{}l}{\textit{Attention and latent-frame selection (\cref{tab:supp-policy-designs,tab:supp-latent-frames}); MLP projection}} \\
Frame-causal attention & 4.455 & 4.425 & 4.572 & 4.516 & 4.499 & 4.509 & \result{4.484}{0.078} & \result{4.508}{0.009} \\
5 latent frames & 4.625 & 4.555 & 4.403 & 4.526 & 4.439 & 4.570 & \result{4.528}{0.113} & \result{4.512}{0.067} \\
4 latent frames & 4.582 & 4.391 & 4.412 & 4.433 & 4.410 & 4.462 & \result{4.462}{0.105} & \result{4.435}{0.026} \\
3 latent frames & 4.285 & 4.494 & 4.460 & 4.446 & 4.471 & 4.435 & \result{4.413}{0.112} & \result{4.451}{0.018} \\
2 latent frames & 4.394 & 4.512 & 4.617 & 4.476 & 4.502 & 4.600 & \result{4.508}{0.112} & \result{4.526}{0.065} \\
1 latent frame & 3.809 & 4.480 & 4.108 & 4.563 & 4.541 & 4.414 & \result{4.132}{0.336} & \result{4.506}{0.080} \\
\bottomrule
\end{tabular}

\end{minipage}
\par

\clearpage
\endgroup

\end{document}